\pdfoutput=1
\documentclass{article}

\usepackage{arxiv}
\usepackage[utf8]{inputenc}
\usepackage[T1]{fontenc}
\usepackage{amsmath,amssymb,bm}
\usepackage{graphicx}
\usepackage{booktabs}
\usepackage{multirow}
\usepackage{array}
\usepackage{enumitem}
\usepackage{xcolor}
\usepackage{microtype}
\usepackage[numbers,sort&compress]{natbib}
\usepackage[font=normalsize,labelfont=bf,labelsep=period]{caption}
\usepackage[colorlinks=true,linkcolor=blue!60!black,citecolor=blue!60!black,urlcolor=blue!60!black]{hyperref}

\DeclareMathOperator{\sigmoid}{sigmoid}
\DeclareMathOperator{\tr}{tr}
\DeclareMathOperator{\clip}{clip}
\DeclareMathOperator{\diag}{diag}

\title{Unified $SE(3)$ Whole-Body Trajectory Optimization and Command-Adjustable Agile Motion Imitation for Wheeled-Quadruped Robots}

\renewcommand{\shorttitle}{Unified $SE(3)$ Whole-Body Trajectory Optimization and Agile Motion Imitation}
\renewcommand{\headeright}{A Preprint}
\renewcommand{\undertitle}{A Preprint}

\author{
  Shichao Zhou \qquad Yulin Wang \\
  School of Mechanical Engineering \\
  Nanjing University of Science and Technology, Nanjing 210094, China \\
  \texttt{njustsmezsc@njust.edu.cn}
}

\date{}

\begin{document}
\maketitle

\begin{abstract}
Wheeled-quadruped robots combine fast wheeled driving with active legged posture adaptation, yet agile motion control remains limited in both trajectory generation and closed-loop tracking.
On the generation side, wheeled-quadruped morphologies lack biological motion-capture references, and existing trajectory optimization (TO) approaches often rely on simplified single rigid-body dynamics (SRBD) or centroidal models while requiring per-skill weight retuning.
On the tracking side, imitation learning policies mostly replay fixed offline trajectories, whereas covering continuous command ranges via dense offline libraries or per-step online inverse kinematics (IK) incurs high memory or runtime overhead.
We present a framework that links $SE(3)$ whole-body TO with online differentiable world-model imitation learning for wheeled-quadruped agile skills.
For motion generation, $SE(3)$ Lie-group and tangent-space parameterizations are propagated through SRBD warm-starting, full-body dynamics residual correction, and full-body TO.
Together with a tri-state contact phase template and physical quantity normalization across staged costs, a single frozen weight set produces diverse agile motions without per-task retuning.
For motion imitation, we train two policies using the same online differentiable world-model framework and policy architecture, one for eight continuous command-adjustable skills and one for three fixed long-horizon composite skills, supported by an online motion augmentation scheme combining analytical pose and velocity scaling with an offline precomputed bipedal IK lookup table and online linear interpolation.
Evaluations are conducted in MuJoCo simulation using the rigid-body model of our wheeled-quadruped robot ZW1.
Under one frozen weight set, all 11 agile motions meet the specified feasibility and objective-stability stopping criteria in 24.03\,s total solve time, cutting solve time by 40.8\% for a 1.69$\times$ speedup relative to omitting the SRBD warm-start.
Compared with real-time GPU online iterative IK over 8,000 training iterations, online motion augmentation reduces wall-clock training time from 41.4\,min to 16.2\,min for a 2.56$\times$ end-to-end speedup and raises steady-state iteration throughput by 2.90$\times$ from 3.25 to 9.42\,it/s, while matching jump and bipedal height tracking errors with moderately higher bipedal pitch error.
Across all tested command settings covering 8 adjustable skills and 3 fixed long-horizon composite skills, the learned policies complete 100\% of evaluation rollouts without failure termination.
Mean tracking errors reach 0.69--1.45\,cm for translational jumps, 0.61$^\circ$--0.75$^\circ$ for yaw jumps, and 0.68\,mm and 0.47\,mm for front handstand and rear wheelstand height control; relative to a fixed-trajectory baseline, nominal return drops by 0.3\% while mean nominal base RMSE increases from 1.11 to 1.55\,cm.
\end{abstract}


\section{Introduction}

Wheeled-quadruped robots pair wheeled driving speed with legged posture control for rescue, inspection, and rough-terrain mobility~\cite{bjelonic2023survey,zhu2024overview}.
Agile maneuvers such as omnidirectional jumping, rolling-run-up leaping, bipedal handstands and wheelstands, and multi-stage transitions further extend their reach across wide gaps and confined observation spaces.
Placing heavy hub motors and tires at the distal leg ends, however, introduces strong limb inertia alongside abrupt transitions among locked braking, pure rolling, and aerial phases.

Agile control involves two coupled problems: generating dynamically feasible reference motions and tracking them in closed loop.
Manual keyframe animation rarely guarantees dynamic feasibility during explosive maneuvers, while motion-capture retargeting relies on human or animal data that do not match wheeled-quadruped kinematics~\cite{grandia2023doc}.
Dynamics-based trajectory optimization (TO) computes physically feasible trajectories under multi-body dynamics, contact constraints, and actuator bounds~\cite{posa2014direct,dai2014whole}, yet three practical difficulties persist.
First, simplified SRBD or centroidal models ignore heavy wheeled-leg inertia and cannot directly enforce joint torque limits or 48\,V motor torque--speed (T--N) envelopes~\cite{winkler2018gait,bjelonic2022offline}.
Second, full-body TO captures exact link dynamics but is high-dimensional and nonconvex; Euler-angle SRBD warm-starts encounter singularities near $\pm 90^\circ$ pitch during bipedal handstands and wheelstands, and inserting SRBD contact forces directly into full-body dynamics leaves large floating-base residuals.
Third, agile behaviors span very different physical and temporal scales, from 1.3\,s explosive jumps to 6.9\,s bipedal transitions, which typically requires per-skill weight retuning or external guide trajectories.

For closed-loop tracking, model predictive control (MPC) and whole-body control (WBC) carry heavy online solve cost and degrade when contact models deviate from reality~\cite{bjelonic2022offline}.
Reinforcement-learning motion imitation improves robustness through parallel simulation and domain randomization~\cite{peng2018deepmimic,liu2025opt2skill,liao2025beyondmimic}, but wheeled-quadruped agile imitation remains limited mostly to fixed offline trajectory replay rather than continuous modulation of jump distance, apex height, yaw angle, or bipedal support height.
Pre-optimizing dense offline trajectory banks over continuous command spaces is expensive to generate and store, whereas running iterative IK at every simulation step to adjust bipedal support legs slows training substantially.

We present a motion generation and imitation control pipeline for wheeled-quadruped robots that pairs $SE(3)$ whole-body TO with online differentiable world-model imitation learning.
Our main contributions are as follows:
\begin{enumerate}[leftmargin=2em]
  \item An integrated offline TO and proprioceptive imitation pipeline covering omnidirectional jumps, bipedal handstands and wheelstands, and long-horizon composite maneuvers on a wheeled-quadruped platform.
  \item A single-weight $SE(3)$ whole-body TO formulation with an $SE(3)$-manifold SRBD warm-start, full-body dynamics residual correction, and joint torque initialization. Combined with physical quantity normalization and contact-driven staged costs, diverse agile motions converge reliably under one frozen weight set.
  \item A shared world-model imitation training framework and policy architecture supporting both fixed long-horizon composite trajectories and continuous command-adjustable skills, paired with an online motion augmentation method that combines analytical pose and velocity scaling with an offline precomputed bipedal IK lookup table and online linear interpolation.
\end{enumerate}

\section{Related Work}

\subsection{Dynamics-Based Offline Trajectory Optimization}

Offline trajectory generation for legged and wheeled-legged robots has evolved from SRBD and centroidal dynamics toward full-body multi-body formulations.
Winkler et al.~\cite{winkler2018gait} introduced TOWR to jointly optimize base motion, footholds, and contact timing under SRBD, and Bratta et al.~\cite{bratta2020hardware} added approximate torque and collision limits.
For wheeled-legged systems, Belli et al.~\cite{belli2021optimization} and Medeiros et al.~\cite{medeiros2020trajectory} embedded pure-rolling kinematics into SRBD to plan hybrid driving and stepping motions.
For aerial jumping, Song et al.~\cite{song2022optimal} and Wang et al.~\cite{wang2023unified} used heuristic SRBD and lumped-leg-inertia models to synthesize yaw jumps and flips.
To represent limb mass distribution more faithfully, later studies employed centroidal and composite rigid-body dynamics~\cite{ahn2021versatile,papatheodorou2024momentum}.
Geilinger et al.~\cite{geilinger2020computational} jointly optimized legged-wheeled robot designs and rolling or stepping motions with continuation-based warm-starting, while Bjelonic et al.~\cite{bjelonic2022offline} constructed offline motion libraries and online MPC for the wheeled ANYmal platform to execute step climbing, rapid turns, and dance skills.
Even so, reduced-order models do not enforce per-joint torque and motor T--N envelopes directly.

Full-body TO explicitly captures link inertial coupling and actuator constraints~\cite{posa2014direct,mastalli2020crocoddyl}, but strong nonconvexity makes convergence sensitive to initialization.
Nguyen and Nguyen~\cite{nguyen2022contact} used SRBD to warm-start contact timing and base motion for 3D quadruped jumping, yet Euler-angle orientations remain singular near $\pm 90^\circ$ pitch.
Tsiatsianas et al.~\cite{tsiatsianas2025comparative} compared floating-base parameterizations under direct transcription and showed that $SE(3)$ tangent-space coordinates avoid both gimbal lock and unit-quaternion constraints.
Building on $SE(3)$ tangent-space TO, Tsikelis et al.~\cite{tsikelis2025ahmp} proposed AHMP to discover multi-contact sequences for agile humanoid motion planning.
Here we propagate $SE(3)$ Lie-group and tangent-space coordinates through SRBD warm-starting, full-body dynamics residual correction, and full-body TO for wheeled-quadruped robots, using a $\{\mathrm{fixed},\,\mathrm{rolling},\,\mathrm{swing}\}$ contact template and physical quantity normalization to solve diverse skills under one fixed weight set.

\subsection{Imitation Learning and Command-Adjustable Agile Control}

Motion imitation turns offline reference trajectories into closed-loop controllers resilient to disturbances.
DeepMimic~\cite{peng2018deepmimic} combined explicit reference-tracking rewards with reinforcement learning for physics-based skill replay, whereas ASE~\cite{peng2022ase} combined adversarial imitation learning with unsupervised skill discovery to learn reusable latent skill embeddings.
Subsequent works scaled motion imitation to multi-skill quadruped policies~\cite{klipfel2023learning} and whole-body humanoid control with sim-to-real alignment~\cite{liu2025opt2skill,he2025asap,liao2025beyondmimic}.
For wheeled-legged robots, Vollenweider et al.~\cite{vollenweider2023multiamp} trained multiple adversarial motion priors in Multi-AMP for driving, crouching, and bipedal transitions, though adversarial style rewards do not enforce frame-accurate tracking over long-horizon jumps or precise height targets.
Standard model-free algorithms such as PPO also require large sample budgets on multi-skill tracking.
To improve sample efficiency, SHAC~\cite{xu2022shac} backpropagates short-horizon policy gradients directly through a differentiable physics simulator, whereas SuperMimic~\cite{liao2026supermimic} learns a single differentiable world model from rigid-body simulator rollouts and computes analytic policy gradients through short imagined trajectories.

Several studies have also investigated command-conditioned agile control beyond fixed trajectory replay.
In quadruped jumping, Yang et al.~\cite{yang2023cajun}, Bellegarda et al.~\cite{bellegarda2024robust}, and Atanassov et al.~\cite{atanassov2025curriculum} modulated jump distance and landing locations through hierarchical centroidal controllers, TO-guided learning, or reference-free curricula.
For wheeled-legged robots, Yu et al.~\cite{yu2023hierarchical} and Xia et al.~\cite{xia2025jump} controlled bipedal jump height and distance with reduced-order spring-loaded inverted pendulum models, while Li Noce et al.~\cite{linoce2025stable} focused on fixed-posture two-leg balancing.
Few wheeled-quadruped imitation controllers support both fixed long-horizon composite skills and continuous modulation of omnidirectional jump distance, apex height, yaw angle, and bipedal support height within one policy architecture.
We pair an online differentiable world model with offline precomputed bipedal IK lookup tables and analytical online motion augmentation to cover continuous command ranges at low runtime cost.

\section{Motion Generation via \texorpdfstring{$SE(3)$}{SE(3)} Whole-Body Trajectory Optimization}

\subsection{Kinematic Representation on the \texorpdfstring{$SE(3)$}{SE(3)} Lie Group and Tangent Space}

A wheeled-quadruped robot is a floating-base multi-rigid-body system.
For a platform with 12 leg joints and 4 wheel joints totaling $n=16$ actuated degrees of freedom, the configuration space is $\mathcal{Q} = SE(3) \times \mathbb{R}^{n\times 1}$.
The base pose relative to the world frame is represented by the homogeneous transformation matrix:
\begin{equation}
  \boldsymbol{T}_{\mathrm{sb}} = \begin{bmatrix} \boldsymbol{R}_{\mathrm{sb}} & {}^{\mathrm{W}}\boldsymbol{p}_{\mathrm{b}} \\ \mathbf{0}^{\mathrm{T}} & 1 \end{bmatrix} \in SE(3)
\end{equation}
To facilitate numerical optimization on the nonlinear manifold $SE(3)$, we introduce its Lie algebra $\mathfrak{se}(3)$ at the identity.
An element of $\mathfrak{se}(3)$ is parameterized by a six-dimensional vector $\boldsymbol{\eta}_{\mathrm{b}} = [\boldsymbol{\rho}_{\mathrm{b}}^{\mathrm{T}}\;\; \boldsymbol{\varphi}_{\mathrm{b}}^{\mathrm{T}}]^{\mathrm{T}} \in \mathbb{R}^{6\times 1}$, where $\boldsymbol{\rho}_{\mathrm{b}} \in \mathbb{R}^{3\times 1}$ is associated with translation and $\boldsymbol{\varphi}_{\mathrm{b}} \in \mathbb{R}^{3\times 1}$ is the rotation vector.
The corresponding matrix representation is $\boldsymbol{\eta}_{\mathrm{b}}^{\wedge} = \begin{bmatrix} \boldsymbol{\varphi}_{\mathrm{b}}^{\wedge} & \boldsymbol{\rho}_{\mathrm{b}} \\ \mathbf{0}^{\mathrm{T}} & 0 \end{bmatrix}$ with skew-symmetric matrix $\boldsymbol{\varphi}_{\mathrm{b}}^{\wedge} \in \mathfrak{so}(3)$.
The Lie group $SE(3)$ and Lie algebra $\mathfrak{se}(3)$ are connected via the exponential and logarithmic maps:
\begin{equation}
  \boldsymbol{T}_{\mathrm{sb}} = \mathrm{Exp}_{SE(3)}(\boldsymbol{\eta}_{\mathrm{b}}), \qquad
  \boldsymbol{\eta}_{\mathrm{b}} = \mathrm{Log}_{SE(3)}(\boldsymbol{T}_{\mathrm{sb}})
\end{equation}
Compared with Euler angles, this parameterization avoids gimbal-lock singularities at large pitch angles.
Compared with unit quaternions, it uses minimal rotation coordinates without unit-norm constraints or $\pm\boldsymbol{q}$ double coverage.
The generalized configuration $\boldsymbol{q} \in \mathbb{R}^{(6+n)\times 1}$ and generalized velocity $\boldsymbol{v} \in \mathbb{R}^{(6+n)\times 1}$ are defined as:
\begin{equation}
  \boldsymbol{q} = \begin{bmatrix} \boldsymbol{\eta}_{\mathrm{b}} \\ \boldsymbol{q}_{\mathrm{j}} \end{bmatrix}, \qquad
  {}^{\mathrm{B}}\boldsymbol{\nu}_{\mathrm{b}} = \begin{bmatrix} {}^{\mathrm{B}}\boldsymbol{v}_{\mathrm{b}} \\ {}^{\mathrm{B}}\boldsymbol{\omega} \end{bmatrix} \in \mathbb{R}^{6\times 1}, \qquad
  \boldsymbol{v} = \begin{bmatrix} {}^{\mathrm{B}}\boldsymbol{\nu}_{\mathrm{b}} \\ \dot{\boldsymbol{q}}_{\mathrm{j}} \end{bmatrix}
\end{equation}
where ${}^{\mathrm{B}}\boldsymbol{v}_{\mathrm{b}} \in \mathbb{R}^{3\times 1}$ and ${}^{\mathrm{B}}\boldsymbol{\omega} \in \mathbb{R}^{3\times 1}$ denote the base linear and angular velocities expressed in the body frame.
In discrete trajectory optimization, let $\Delta t_k$ denote the time step between nodes $k$ and $k+1$ and let $\dot{\boldsymbol{v}}_k = [{}^{\mathrm{B}}\dot{\boldsymbol{\nu}}_{\mathrm{b},k}^{\mathrm{T}}\;\; \ddot{\boldsymbol{q}}_{\mathrm{j},k}^{\mathrm{T}}]^{\mathrm{T}} \in \mathbb{R}^{(6+n)\times 1}$ denote the generalized acceleration.
Velocity updates and manifold state integration follow the semi-implicit Euler scheme:
\begin{equation}
\begin{gathered}
  \boldsymbol{v}_{k+1} = \boldsymbol{v}_k + \Delta t_k \dot{\boldsymbol{v}}_k \\
  \boldsymbol{q}_{\mathrm{j},k+1} = \boldsymbol{q}_{\mathrm{j},k} + \Delta t_k \dot{\boldsymbol{q}}_{\mathrm{j},k+1} \\
  \boldsymbol{T}_{\mathrm{sb},k+1} = \boldsymbol{T}_{\mathrm{sb},k}\,\mathrm{Exp}_{SE(3)}\!\big(\Delta t_k {}^{\mathrm{B}}\boldsymbol{\nu}_{\mathrm{b},k+1}\big) \\
  \boldsymbol{\eta}_{\mathrm{b},k+1} = \mathrm{Log}_{SE(3)}\!\Big(\mathrm{Exp}_{SE(3)}(\boldsymbol{\eta}_{\mathrm{b},k})\,\mathrm{Exp}_{SE(3)}\!\big(\Delta t_k {}^{\mathrm{B}}\boldsymbol{\nu}_{\mathrm{b},k+1}\big)\Big)
\end{gathered}
\end{equation}
For brevity, we denote this manifold state integration by $\boldsymbol{q}_{k+1} = \boldsymbol{q}_k \oplus (\Delta t_k \boldsymbol{v}_{k+1})$.

\subsection{Contact Mode Definition and Whole-Body TO Formulation}

Generating jumping, bipedal handstand and wheelstand, and composite maneuvers is formulated as a unified finite-horizon optimal control problem.
Let a motion horizon comprise $N_{\mathrm{ph}}$ consecutive contact phases, where phase $s$ of duration $T_s$ is divided uniformly into $N_s$ intervals with time step $\Delta t_s = T_s / N_s$.
Direct transcription discretizes the horizon into $N_k = 1 + \sum_{s=1}^{N_{\mathrm{ph}}} N_s$ nodes, yielding a finite-dimensional nonlinear program.
At node $k$, the state vector $\boldsymbol{x}_k \in \mathbb{R}^{44\times 1}$ and input vector $\boldsymbol{u}_k$ are defined as:
\begin{equation}
  \boldsymbol{x}_k = \begin{bmatrix} \boldsymbol{q}_k^{\mathrm{T}} & \boldsymbol{v}_k^{\mathrm{T}} \end{bmatrix}^{\mathrm{T}} = \begin{bmatrix} \boldsymbol{\eta}_{\mathrm{b},k}^{\mathrm{T}} & \boldsymbol{q}_{\mathrm{j},k}^{\mathrm{T}} & {}^{\mathrm{B}}\boldsymbol{\nu}_{\mathrm{b},k}^{\mathrm{T}} & \dot{\boldsymbol{q}}_{\mathrm{j},k}^{\mathrm{T}} \end{bmatrix}^{\mathrm{T}}, \qquad
  \boldsymbol{u}_k = \begin{bmatrix} \dot{\boldsymbol{v}}_k^{\mathrm{T}} & \boldsymbol{\tau}_k^{\mathrm{T}} & \big\{{}^{\mathrm{W}}\boldsymbol{f}_{\mathrm{c},i,k}^{\mathrm{T}}\big\}_{i\in\boldsymbol{C}_k} \end{bmatrix}^{\mathrm{T}}
\end{equation}
where $\dot{\boldsymbol{v}}_k \in \mathbb{R}^{22\times 1}$ is the generalized acceleration, $\boldsymbol{\tau}_k \in \mathbb{R}^{16\times 1}$ is the joint torque vector, and $\boldsymbol{C}_k \subseteq \{0,1,2,3\}$ is the index set of stance wheels ordered as front-left, front-right, rear-left, and rear-right.
The vector ${}^{\mathrm{W}}\boldsymbol{f}_{\mathrm{c},i,k} = [{}^{\mathrm{W}}f_{\mathrm{c},i,k,x}\;\; {}^{\mathrm{W}}f_{\mathrm{c},i,k,y}\;\; {}^{\mathrm{W}}f_{\mathrm{c},i,k,z}]^{\mathrm{T}} \in \mathbb{R}^{3\times 1}$ denotes the world-frame ground reaction force applied at wheel-ground contact point ${}^{\mathrm{W}}\boldsymbol{p}_{\mathrm{c},i,k}$.

Each wheel's interaction with the ground is categorized into three contact modes.
The fixed-stance mode $\mathrm{fixed}$, abbreviated $\mathrm{F}$, locks the wheel center without horizontal slip for in-place jump takeoff, stationary landing, and bipedal support.
The rolling-stance mode $\mathrm{rolling}$, abbreviated $\mathrm{R}$, permits pure rolling along the heading direction while preventing lateral slip for wheeled run-ups and rolling braking.
The aerial mode $\mathrm{swing}$, abbreviated $\mathrm{S}$, represents a lifted wheel with zero contact force.
Every agile skill is uniquely specified by a contact phase template and task boundary states:
\begin{equation}
  \mathcal{T} = \big\{(N_s, T_s, \boldsymbol{\chi}_s)\big\}_{s=1}^{N_{\mathrm{ph}}}, \qquad
  \boldsymbol{\chi}_s = \begin{bmatrix} \chi_{0,s} & \chi_{1,s} & \chi_{2,s} & \chi_{3,s} \end{bmatrix}^{\mathrm{T}}, \qquad
  \chi_{i,s} \in \{\mathrm{fixed},\, \mathrm{rolling},\, \mathrm{swing}\}
\end{equation}
Mapping phase contact modes to interior discrete nodes yields $\boldsymbol{\chi}_k = [\chi_{0,k}\;\; \chi_{1,k}\;\; \chi_{2,k}\;\; \chi_{3,k}]^{\mathrm{T}}$.
Table~\ref{tab:contact_templates} lists the four-wheel contact sequences for representative agile skills.

\begin{table}[htbp]
\centering
\caption{Four-wheel contact phase sequences for representative agile motions, where $\mathrm{F}$, $\mathrm{R}$, and $\mathrm{S}$ denote $\mathrm{fixed}$, $\mathrm{rolling}$, and $\mathrm{swing}$, respectively, and $N_{\mathrm{hop}}$ denotes the number of consecutive hops.}
\label{tab:contact_templates}
\begin{tabular}{@{}ll@{}}
\toprule
\textbf{Agile Motion Category} & \textbf{Contact Phase Sequence} \\
\midrule
Forward / Backward / Left / Right / In-Place Yaw Jump & $[\mathrm{F}\;\mathrm{F}\;\mathrm{F}\;\mathrm{F}] \to [\mathrm{S}\;\mathrm{S}\;\mathrm{S}\;\mathrm{S}] \to [\mathrm{F}\;\mathrm{F}\;\mathrm{F}\;\mathrm{F}]$ \\
Continuous $N_{\mathrm{hop}}$-Hop Jump & $[\mathrm{F}\;\mathrm{F}\;\mathrm{F}\;\mathrm{F}] \to ([\mathrm{S}\;\mathrm{S}\;\mathrm{S}\;\mathrm{S}] \to [\mathrm{F}\;\mathrm{F}\;\mathrm{F}\;\mathrm{F}]) \times N_{\mathrm{hop}}$ \\
Rolling Jump & $[\mathrm{R}\;\mathrm{R}\;\mathrm{R}\;\mathrm{R}] \to [\mathrm{S}\;\mathrm{S}\;\mathrm{S}\;\mathrm{S}] \to [\mathrm{R}\;\mathrm{R}\;\mathrm{R}\;\mathrm{R}]$ \\
Front Handstand & $[\mathrm{F}\;\mathrm{F}\;\mathrm{F}\;\mathrm{F}] \to [\mathrm{F}\;\mathrm{F}\;\mathrm{S}\;\mathrm{S}] \to [\mathrm{F}\;\mathrm{F}\;\mathrm{F}\;\mathrm{F}]$ \\
Rear Wheelstand & $[\mathrm{F}\;\mathrm{F}\;\mathrm{F}\;\mathrm{F}] \to [\mathrm{S}\;\mathrm{S}\;\mathrm{F}\;\mathrm{F}] \to [\mathrm{F}\;\mathrm{F}\;\mathrm{F}\;\mathrm{F}]$ \\
Handstand-to-Wheelstand Transition & $[\mathrm{F}\;\mathrm{F}\;\mathrm{F}\;\mathrm{F}] \to [\mathrm{F}\;\mathrm{F}\;\mathrm{S}\;\mathrm{S}] \to [\mathrm{S}\;\mathrm{S}\;\mathrm{F}\;\mathrm{F}] \to [\mathrm{F}\;\mathrm{F}\;\mathrm{F}\;\mathrm{F}]$ \\
\bottomrule
\end{tabular}
\end{table}

Using these decision variables and contact templates, the $SE(3)$ whole-body trajectory optimization problem is formulated as:
\begin{equation}
\label{eq:unified_nlp}
\begin{aligned}
\min_{\{\boldsymbol{x}_k,\,\boldsymbol{u}_k\}_{k=0}^{N_k-1}} \;& \sum_{k=0}^{N_k-1} w_k\,\ell_k(\boldsymbol{x}_k, \boldsymbol{u}_k;\,\boldsymbol{\chi}_k) \\
\mathrm{s.t.} \;& \boldsymbol{q}_0 = \boldsymbol{q}_{\mathrm{ini}},\;\; \boldsymbol{v}_0 = \mathbf{0} \\
& \boldsymbol{S}_{\mathrm{end}}\boldsymbol{q}_{N_k-1} = \boldsymbol{S}_{\mathrm{end}}\boldsymbol{q}_{\mathrm{end}},\;\; \boldsymbol{v}_{N_k-1} = \mathbf{0},\;\; \dot{\boldsymbol{v}}_{N_k-1} = \mathbf{0} \\
& \boldsymbol{v}_{k+1} = \boldsymbol{v}_k + \Delta t_k \dot{\boldsymbol{v}}_k,\;\; \boldsymbol{q}_{k+1} = \boldsymbol{q}_k \oplus (\Delta t_k \boldsymbol{v}_{k+1}) \\
& \boldsymbol{D}_{\mathrm{scale}}\,\boldsymbol{r}_{\mathrm{dyn},k} = \mathbf{0} \\
& \boldsymbol{q}_{\mathrm{j,min}} \le \boldsymbol{q}_{\mathrm{j},k} \le \boldsymbol{q}_{\mathrm{j,max}},\;\; \dot{\boldsymbol{q}}_{\mathrm{j,min}} \le \dot{\boldsymbol{q}}_{\mathrm{j},k} \le \dot{\boldsymbol{q}}_{\mathrm{j,max}} \\
& |\boldsymbol{\tau}_k| \le \boldsymbol{\tau}_{\mathrm{TN}}(\dot{\boldsymbol{q}}_{\mathrm{j},k}),\;\; \boldsymbol{\phi}_{\mathrm{clr}}(\boldsymbol{q}_k) \ge \boldsymbol{b}_{\mathrm{clr},k} \\
& \forall i \in \{0,1,2,3\}: \\
& \quad \chi_{i,k} \in \{\mathrm{fixed},\,\mathrm{rolling}\}:\;\; {}^{\mathrm{W}}p_{\mathrm{w},i,z,k} - r_{\mathrm{w}} = 0 \\
& \qquad |{}^{\mathrm{W}}f_{\mathrm{c},i,k,x}| \le \mu {}^{\mathrm{W}}f_{\mathrm{c},i,k,z},\;\; |{}^{\mathrm{W}}f_{\mathrm{c},i,k,y}| \le \mu {}^{\mathrm{W}}f_{\mathrm{c},i,k,z} \\
& \quad \chi_{i,k-1} = \chi_{i,k} = \mathrm{fixed}:\;\; {}^{\mathrm{W}}\boldsymbol{p}_{\mathrm{w},i,xy,k} - {}^{\mathrm{W}}\boldsymbol{p}_{\mathrm{w},i,xy,k-1} = \mathbf{0} \\
& \quad \chi_{i,k-1} = \chi_{i,k} = \mathrm{rolling}:\;\; {}^{\mathrm{W}}\boldsymbol{v}_{\mathrm{w},i,k} + {}^{\mathrm{W}}\boldsymbol{\omega}_{\mathrm{w},i,k} \times \boldsymbol{d}_{\mathrm{off}} = \mathbf{0} \\
& \quad \chi_{i,k-1} \neq \mathrm{swing} \land \chi_{i,k} = \mathrm{swing}:\;\; {}^{\mathrm{W}}p_{\mathrm{w},i,z,k} - r_{\mathrm{w}} = 0,\;\; {}^{\mathrm{W}}\boldsymbol{v}_{\mathrm{c},i,xy,k} = \mathbf{0} \\
& \quad \chi_{i,k-1} = \chi_{i,k} = \mathrm{swing}:\;\; {}^{\mathrm{W}}p_{\mathrm{w},i,z,k} - r_{\mathrm{w}} \ge d_{\mathrm{clr},k}
\end{aligned}
\end{equation}
Here $w_k = 0.5(\Delta t_{k-1} + \Delta t_k)$ is the trapezoidal integration weight, and $\boldsymbol{q}_{\mathrm{ini}}, \boldsymbol{q}_{\mathrm{end}} \in \mathbb{R}^{22\times 1}$ are the initial and terminal generalized configurations.
The terminal selection matrix $\boldsymbol{S}_{\mathrm{end}} \in \mathbb{R}^{18\times 22}$ constrains the floating base and 12 leg joints while leaving the 4 wheel rotation angles free.
The vector $\boldsymbol{r}_{\mathrm{dyn},k} \in \mathbb{R}^{22\times 1}$ represents the full rigid-body dynamics residual of $\boldsymbol{M}(\boldsymbol{q})\dot{\boldsymbol{v}} + \boldsymbol{h}(\boldsymbol{q},\boldsymbol{v}) = \boldsymbol{S}^{\mathrm{T}}\boldsymbol{\tau} + \boldsymbol{J}_{\mathrm{c}}^{\mathrm{T}}\boldsymbol{f}_{\mathrm{c}}$, and $\boldsymbol{D}_{\mathrm{scale}} \in \mathbb{R}^{22\times 22}$ is a diagonal row-scaling matrix that balances residual units.
The bounds $\boldsymbol{q}_{\mathrm{j,min}}, \boldsymbol{q}_{\mathrm{j,max}} \in \mathbb{R}^{16\times 1}$ and $\dot{\boldsymbol{q}}_{\mathrm{j,min}}, \dot{\boldsymbol{q}}_{\mathrm{j,max}} \in \mathbb{R}^{16\times 1}$ enforce joint position and velocity limits, while $\boldsymbol{\tau}_{\mathrm{TN}}(\dot{\boldsymbol{q}}_{\mathrm{j},k}) \in \mathbb{R}^{16\times 1}$ encodes the motor T--N output envelope.
The vector $\boldsymbol{\phi}_{\mathrm{clr}}(\boldsymbol{q}_k) \in \mathbb{R}^{5\times 1}$ measures ground clearance of the base and four knees against lower bounds $\boldsymbol{b}_{\mathrm{clr},k} \in \mathbb{R}^{5\times 1}$, and $\mu$ is the static friction coefficient.
The contact point horizontal velocity ${}^{\mathrm{W}}\boldsymbol{v}_{\mathrm{c},i,xy,k} \in \mathbb{R}^{2\times 1}$ is extracted from ${}^{\mathrm{W}}\boldsymbol{v}_{\mathrm{c},i,k} = {}^{\mathrm{W}}\boldsymbol{v}_{\mathrm{w},i,k} + {}^{\mathrm{W}}\boldsymbol{\omega}_{\mathrm{w},i,k} \times \boldsymbol{d}_{\mathrm{off}}$, where ${}^{\mathrm{W}}\boldsymbol{v}_{\mathrm{w},i,k}$ and ${}^{\mathrm{W}}\boldsymbol{\omega}_{\mathrm{w},i,k}$ are the wheel-center linear and angular velocities, $\boldsymbol{d}_{\mathrm{off}} = [0\;\; 0\;\; -r_{\mathrm{w}}]^{\mathrm{T}}$ is the offset from the wheel center to the ground contact point, and $d_{\mathrm{clr},k}$ is the minimum swing-wheel clearance.
Analytical derivatives of this sparse nonlinear program are computed with Pinocchio~\cite{carpentier2019pinocchio} and solved using the interior-point solver IPOPT~\cite{wachter2006ipopt}.

\subsection{Normalized Unified Cost Function Design}

Joint torques, joint angles, and ground reaction forces differ by orders of magnitude, and agile skills vary widely in motion amplitude, which typically forces weight retuning across tasks.
We address this issue by normalizing all key physical quantities to dimensionless scales and decomposing the stage cost at node $k$ into a base cost $\ell_{\mathrm{base},k}$ plus four staged costs that switch automatically according to the contact sequence and task goal:
\begin{equation}
  \ell_k(\boldsymbol{x}_k, \boldsymbol{u}_k;\,\boldsymbol{\chi}_k) = \ell_{\mathrm{base},k} + \ell_{\mathrm{att},k} + \ell_{\mathrm{vel},k} + \ell_{\mathrm{sym},k} + \ell_{\mathrm{wh},k}
\end{equation}
where $\ell_{\mathrm{att},k}$, $\ell_{\mathrm{vel},k}$, $\ell_{\mathrm{sym},k}$, and $\ell_{\mathrm{wh},k}$ penalize base attitude error, base velocity, left--right asymmetry, and unwanted wheel spin or slip, respectively.
The base cost $\ell_{\mathrm{base},k}$ applies to every discrete node to reduce energy expenditure, regularize leg posture near nominal angles, suppress acceleration spikes, and distribute contact forces across stance wheels:
\begin{equation}
\label{eq:base_cost}
\begin{gathered}
  \ell_{\mathrm{base},k} = w_\tau \sum_{j=1}^{16}\!\left(\frac{\tau_{j,k}}{\tau_{\max,j}}\right)^{\!2}
  + w_{\mathrm{q}}(\boldsymbol{\chi}_k)\sum_{j\in\mathcal{J}_{\mathrm{leg}}}\!\left(\frac{q_{\mathrm{j},j,k}-q_{\mathrm{nom},j,k}}{\Delta q_j}\right)^{\!2} \\
  + w_{\ddot{\mathrm{q}}}\|\ddot{\boldsymbol{q}}_{\mathrm{j},k}\|_2^2 + w_{\mathrm{ab}}\|\boldsymbol{E}_{\mathrm{ab},k}{}^{\mathrm{B}}\dot{\boldsymbol{\nu}}_{\mathrm{b},k}\|_2^2
  + w_{\mathrm{f}}\sum_{i\in\boldsymbol{C}_k}\!\left\|\frac{{}^{\mathrm{W}}\boldsymbol{f}_{\mathrm{c},i,k}}{mg}\right\|_2^2
\end{gathered}
\end{equation}
Here $\tau_{\max,j}$ is the peak torque of joint $j$, $\Delta q_j$ is the joint angle normalization factor, $\mathcal{J}_{\mathrm{leg}}$ is the index set of the 12 leg joints, and $q_{\mathrm{nom},j,k}$ is the nominal joint angle.
The posture weight $w_{\mathrm{q}}(\boldsymbol{\chi}_k)$ takes a smaller value during stance to permit deep crouching and a larger value during flight and touchdown to stabilize posture.
The selection matrix $\boldsymbol{E}_{\mathrm{ab},k}$ retains only the three angular acceleration components when all four wheels are airborne so as not to penalize ballistic translation.
All scalar weights $w_\tau, w_{\ddot{\mathrm{q}}}, w_{\mathrm{ab}}, w_{\mathrm{f}}$ remain fixed across every agile motion.

The four staged cost terms are defined as:
\begin{equation}
  \ell_{\mathrm{att},k} = \begin{cases}
    2w_{\mathrm{o}}\big(1 - \boldsymbol{e}_3^{\mathrm{T}}\boldsymbol{R}_{\mathrm{sb},k}\boldsymbol{e}_3\big), & \text{yaw-changing phase} \\
    w_{\mathrm{o}}\big(3 - \tr(\boldsymbol{R}_{\mathrm{ref},k}^{\mathrm{T}}\boldsymbol{R}_{\mathrm{sb},k})\big), & \text{constant-yaw phase}
  \end{cases}
\end{equation}
\begin{equation}
  \ell_{\mathrm{vel},k} = w_{\mathrm{v}}\big\|\boldsymbol{E}_{\mathrm{v}}(\boldsymbol{\chi}_k){}^{\mathrm{B}}\boldsymbol{v}_{\mathrm{b},k}\big\|_2^2 + w_{\omega}\|{}^{\mathrm{B}}\boldsymbol{\omega}_{\mathrm{b},k}\|_2^2
\end{equation}
\begin{equation}
\begin{gathered}
  \ell_{\mathrm{sym},k} = w_{\mathrm{sym}}\sum_{(l,r)\in\mathcal{P}_{\mathrm{LR}}}\!\left(\frac{q_{\mathrm{j},l,k} - s_{\mathrm{lr}}q_{\mathrm{j},r,k}}{\Delta q_{\mathrm{sym}}}\right)^{\!2} \\
  \ell_{\mathrm{wh},k} = w_{\mathrm{w}}\|\dot{\boldsymbol{q}}_{\mathrm{wh},k}\|_2^2 + w_{\mathrm{pin}}\sum_{i\in\mathcal{L}_k}\big\|{}^{\mathrm{W}}\boldsymbol{p}_{\mathrm{w},i,xy,k}-{}^{\mathrm{W}}\boldsymbol{p}_{\mathrm{w},i,xy,k-1}\big\|_2^2
\end{gathered}
\end{equation}
where $w_{\mathrm{o}}$ is a fixed attitude weight, $\boldsymbol{R}_{\mathrm{ref},k}\in SO(3)$ is the reference rotation matrix, and $\boldsymbol{e}_3=[0\;\;0\;\;1]^{\mathrm{T}}$.
The velocity cost $\ell_{\mathrm{vel},k}$ damps base oscillation during landing and bipedal support; the selection matrix $\boldsymbol{E}_{\mathrm{v}}(\boldsymbol{\chi}_k)$ equals $\mathbb{I}_3$ in $\mathrm{fixed}$ mode and $\diag(0,1,1)$ in $\mathrm{rolling}$ mode to allow free forward rolling.
The set $\mathcal{P}_{\mathrm{LR}}$ collects symmetric left--right leg joint pairs with sign factor $s_{\mathrm{lr}}\in\{-1,1\}$ and normalization scale $\Delta q_{\mathrm{sym}}$.
Finally, $\dot{\boldsymbol{q}}_{\mathrm{wh},k}\in\mathbb{R}^{4\times 1}$ denotes the four wheel velocities, and $\mathcal{L}_k = \{i \mid \chi_{i,k-1}=\mathrm{fixed}\land\chi_{i,k}=\mathrm{swing}\}$ identifies wheels lifting off from $\mathrm{fixed}$ stance to suppress airborne wheel spin and liftoff slip.

\subsection{\texorpdfstring{$SE(3)$}{SE(3)}-Manifold SRBD Warm-Start}

Whole-body TO simultaneously optimizes configurations, velocities, accelerations, joint torques, and contact forces across contact switches.
Purely kinematic initializations fail to supply consistent contact forces and joint torques, which slows convergence or causes divergence on large-pitch bipedal motions.
Conversely, Euler-angle SRBD warm-starts suffer from singularities near $\pm 90^\circ$ pitch and cannot interface directly with $SE(3)$ whole-body TO.
We therefore construct an $SE(3)$-manifold SRBD warm-start that generates dynamically consistent initial trajectories $\{\boldsymbol{x}_k^{(0)}, \boldsymbol{u}_k^{(0)}\}_{k=0}^{N_k-1}$ directly from the contact template.
First, given boundary poses and Table~\ref{tab:contact_templates}, we interpolate generalized configurations $\{\boldsymbol{q}_k^{(0)}\}_{k=0}^{N_k-1}$ on $SE(3)$ and apply Lie-group finite differences to compute singularity-free velocities $\boldsymbol{v}_k^{(0)}$, accelerations $\dot{\boldsymbol{v}}_k^{(0)}$, world-frame center-of-mass acceleration ${}^{\mathrm{W}}\ddot{\boldsymbol{p}}_{\mathrm{G},k}^{(0)}$, base angular velocity ${}^{\mathrm{W}}\boldsymbol{\omega}_{\mathrm{b},k}^{(0)}$, and angular acceleration ${}^{\mathrm{W}}\dot{\boldsymbol{\omega}}_{\mathrm{b},k}^{(0)}$.
Two sequential stages then construct the initial forces and torques.

\textit{1) SRBD contact force pre-allocation.}
At each discrete node, a quadratic program pre-allocates wheel contact forces ${}^{\mathrm{W}}\boldsymbol{f}_{\mathrm{srb},k} \in \mathbb{R}^{12\times 1}$:
\begin{equation}
\label{eq:srbd_qp}
\begin{gathered}
  \min_{{}^{\mathrm{W}}\boldsymbol{f}_{\mathrm{srb},k}}\;\frac{1}{2}\big\|\boldsymbol{A}_{\mathrm{srb},k}\,{}^{\mathrm{W}}\boldsymbol{f}_{\mathrm{srb},k} - \boldsymbol{b}_{\mathrm{srb},k}\big\|_2^2 + \frac{\rho_{\mathrm{s}}}{2}\big\|{}^{\mathrm{W}}\boldsymbol{f}_{\mathrm{srb},k}\big\|_2^2 \\
  \mathrm{s.t.}\;\; \forall i\in\{0,1,2,3\}: \\
  \chi_{i,k}\in\{\mathrm{fixed},\,\mathrm{rolling}\}:\; {}^{\mathrm{W}}f_{\mathrm{srb},i,k,z} \ge f_{\min} \\
  \chi_{i,k}=\mathrm{swing}:\; {}^{\mathrm{W}}\boldsymbol{f}_{\mathrm{srb},i,k}=\mathbf{0}
\end{gathered}
\end{equation}
where $\rho_{\mathrm{s}}>0$ is a regularization weight, $f_{\min}>0$ is the minimum stance normal force, and $\boldsymbol{A}_{\mathrm{srb},k}\in\mathbb{R}^{6\times 12}$ and $\boldsymbol{b}_{\mathrm{srb},k}\in\mathbb{R}^{6\times 1}$ are given by:
\begin{equation}
\begin{gathered}
  \boldsymbol{A}_{\mathrm{srb},k} = \begin{bmatrix} \mathbb{I}_3 & \cdots & \mathbb{I}_3 \\ [{}^{\mathrm{W}}\boldsymbol{p}_{\mathrm{c},0,k} - {}^{\mathrm{W}}\boldsymbol{p}_{\mathrm{G},k}]_\times & \cdots & [{}^{\mathrm{W}}\boldsymbol{p}_{\mathrm{c},3,k} - {}^{\mathrm{W}}\boldsymbol{p}_{\mathrm{G},k}]_\times \end{bmatrix} \\
  \boldsymbol{b}_{\mathrm{srb},k} = \begin{bmatrix} m\big({}^{\mathrm{W}}\ddot{\boldsymbol{p}}_{\mathrm{G},k}^{(0)} - {}^{\mathrm{W}}\boldsymbol{g}\big) \\ {}^{\mathrm{W}}\boldsymbol{I}_k\,{}^{\mathrm{W}}\dot{\boldsymbol{\omega}}_{\mathrm{b},k}^{(0)} + {}^{\mathrm{W}}\boldsymbol{\omega}_{\mathrm{b},k}^{(0)} \times \big({}^{\mathrm{W}}\boldsymbol{I}_k\,{}^{\mathrm{W}}\boldsymbol{\omega}_{\mathrm{b},k}^{(0)}\big) \end{bmatrix}
\end{gathered}
\end{equation}
Here ${}^{\mathrm{W}}\boldsymbol{I}_k = \boldsymbol{R}_{\mathrm{sb},k}^{(0)}{}^{\mathrm{B}}\boldsymbol{I}(\boldsymbol{R}_{\mathrm{sb},k}^{(0)})^{\mathrm{T}} \in \mathbb{R}^{3\times 3}$ is the world-frame composite inertia tensor.
Unlike small-angle Euler SRBD formulations, this expression preserves the exact attitude-dependent inertia and quadratic gyroscopic torque required for large-pitch agile maneuvers.

\textit{2) Full-body dynamics residual correction and torque initialization.}
Because SRBD neglects leg-link and wheel inertial effects, substituting ${}^{\mathrm{W}}\boldsymbol{f}_{\mathrm{srb},k}$ directly into the full-body dynamics leaves a floating-base residual $\boldsymbol{\tau}_{\mathrm{base},k}\in\mathbb{R}^{6\times 1}$.
We solve a regularized least-squares problem using the contact mode vector $\boldsymbol{\chi}_k$ to compute a force correction $\Delta{}^{\mathrm{W}}\boldsymbol{f}_{\mathrm{c},k}\in\mathbb{R}^{12\times 1}$ and project the corrected forces onto the friction cone to obtain initial contact forces ${}^{\mathrm{W}}\boldsymbol{f}_{\mathrm{c},k}^{(0)}\in\mathbb{R}^{12\times 1}$:
\begin{equation}
\label{eq:rnea_residual_corr}
  \begin{cases}
    {}^{\mathrm{W}}\boldsymbol{f}_{\mathrm{c},k}^{(0)} = \Pi_{\mathcal{K}_\mu}\!\Big({}^{\mathrm{W}}\boldsymbol{f}_{\mathrm{srb},k} + \Delta{}^{\mathrm{W}}\boldsymbol{f}_{\mathrm{c},k}\Big) \\
    \Delta{}^{\mathrm{W}}\boldsymbol{f}_{\mathrm{c},k} = \Big(\boldsymbol{A}_{\mathrm{base},k}^{\mathrm{T}}(\boldsymbol{\chi}_k)\boldsymbol{A}_{\mathrm{base},k}(\boldsymbol{\chi}_k) + \rho_{\mathrm{s}}\mathbb{I}_{12}\Big)^{-1}\boldsymbol{A}_{\mathrm{base},k}^{\mathrm{T}}(\boldsymbol{\chi}_k)\,\boldsymbol{\tau}_{\mathrm{base},k}
  \end{cases}
\end{equation}
where $\boldsymbol{A}_{\mathrm{base},k}(\boldsymbol{\chi}_k)\in\mathbb{R}^{6\times 12}$ consists of the first 6 rows of the contact Jacobian transpose $\boldsymbol{J}_{\mathrm{c}}^{\mathrm{T}}$ with columns zeroed for $\mathrm{swing}$ wheels.
The projection operator $\Pi_{\mathcal{K}_\mu}$ enforces normal force lower bounds $f_{\min}$ and clamps tangential forces inside the friction pyramid in~\eqref{eq:unified_nlp}.
Finally, substituting ${}^{\mathrm{W}}\boldsymbol{f}_{\mathrm{c},k}^{(0)}$ into the full-body inverse dynamics via the recursive Newton--Euler algorithm (RNEA) yields dynamically consistent initial joint torques $\boldsymbol{\tau}_k^{(0)}\in\mathbb{R}^{16\times 1}$, completing $\{\boldsymbol{x}_k^{(0)}, \boldsymbol{u}_k^{(0)}\}_{k=0}^{N_k-1}$.

\section{Unified Imitation Learning Framework for Agile Motions}

We organize agile motions into two task families.
Long-horizon composite skills including the triple jump, rolling jump, and handstand-to-wheelstand transition emphasize full sequential execution and are trained on fixed reference trajectories.
Single omnidirectional jumps and bipedal handstand or wheelstand skills accept a continuous target command $\boldsymbol{c}_{\mathrm{tar}} = [d_{\mathrm{jump}}\;\; h_{\mathrm{jump}}\;\; \vartheta_{\mathrm{jump}}\;\; h_{\mathrm{stand}}]^{\mathrm{T}} \in \mathbb{R}^{4\times 1}$, whose four components specify target jump distance, apex height, in-place yaw angle, and bipedal support height, as summarized in Table~\ref{tab:cmd_def}.

\begin{table}[htbp]
\centering
\caption{Command structure and target command vector $\boldsymbol{c}_{\mathrm{tar}}$ across agile motion families.}
\label{tab:cmd_def}
\setlength{\tabcolsep}{4.5pt}
\begin{tabular}{@{}lll@{}}
\toprule
\textbf{Motion Task} & \textbf{Command Type} & \textbf{Target Command $\boldsymbol{c}_{\mathrm{tar}}$} \\
\midrule
Forward / Backward / Left / Right Jump & Continuous distance and height & $[d_{\mathrm{jump}}\;\; h_{\mathrm{jump}}]^{\mathrm{T}}$ \\
In-Place Left / Right Yaw Jump & Continuous yaw angle and height & $[\vartheta_{\mathrm{jump}}\;\; h_{\mathrm{jump}}]^{\mathrm{T}}$ \\
Front Handstand / Rear Wheelstand & Continuous bipedal height & $h_{\mathrm{stand}}$ \\
Triple / Rolling Jump / H2W Transition & Fixed reference trajectory & $\varnothing$ \\
\bottomrule
\end{tabular}
\end{table}

\subsection{Reference Trajectory Construction and Online Motion Augmentation}

Each offline optimized trajectory is resampled at the control period $\Delta t_{\mathrm{ctrl}}$ and evaluated via forward kinematics to obtain poses and velocities for the $|\mathcal{B}|=13$ tracked rigid bodies comprising the base plus the thigh, shank, and wheel of all four legs.
The raw reference state at frame $k$ is defined as:
\begin{equation}
  \boldsymbol{m}_{\mathrm{ref},k} = \Big\{\boldsymbol{q}_{\mathrm{j,ref},k},\; \dot{\boldsymbol{q}}_{\mathrm{j,ref},k},\; \big\{{}^{\mathrm{W}}\boldsymbol{p}_{i,\mathrm{ref},k},\; \boldsymbol{R}_{i,\mathrm{ref},k},\; {}^{\mathrm{W}}\boldsymbol{v}_{i,\mathrm{ref},k},\; {}^{\mathrm{W}}\boldsymbol{\omega}_{i,\mathrm{ref},k}\big\}_{i\in\mathcal{B}}\Big\}
\end{equation}
Fixed-command composite tasks directly use $\mathcal{M}_{\mathrm{ref}} = \{\boldsymbol{m}_{\mathrm{ref},k}\}_{k=0}^{n_{\mathrm{ref}}}$.
For continuous command-adjustable tasks, storing a dense offline trajectory library cannot cover continuous command combinations without high memory cost.
We therefore store only a single nominal reference trajectory per skill and sample target commands $\boldsymbol{c}_{\mathrm{tar}}$ randomly at each parallel environment reset.
Using the nominal peak horizontal jump distance $d_{\mathrm{jump},0}$, peak jump height $h_{\mathrm{jump},0}$, peak yaw angle $\vartheta_{\mathrm{jump},0}$, and peak bipedal standing height $h_{\mathrm{stand},0}$, we compute four scaling factors, setting unused components to 1:
\begin{equation}
  \lambda_{\mathrm{d}} = \frac{d_{\mathrm{jump}}}{d_{\mathrm{jump},0}}, \qquad
  \lambda_{\mathrm{h}} = \frac{h_{\mathrm{jump}}}{h_{\mathrm{jump},0}}, \qquad
  \lambda_{\vartheta} = \frac{\vartheta_{\mathrm{jump}}}{\vartheta_{\mathrm{jump},0}}, \qquad
  \lambda_{\mathrm{stand}} = \frac{h_{\mathrm{stand}}}{h_{\mathrm{stand},0}}
\end{equation}
Online motion augmentation then updates the reference state at the pose and velocity levels.

\textit{1) Pose-level augmentation.}
Horizontal base displacement is scaled linearly relative to the initial frame.
Vertical base height adds smooth weighted offsets governed by $\beta_{\mathrm{jump},k}, \beta_{\mathrm{stand},k}\in[0,1]$ so that nominal standing height, crouch loading, and landing absorption remain undisturbed:
\begin{equation}
\begin{gathered}
  {}^{\mathrm{W}}\boldsymbol{p}_{\mathrm{b,ext},xy,k} = {}^{\mathrm{W}}\boldsymbol{p}_{\mathrm{b,ref},xy,0} + \lambda_{\mathrm{d}}\big({}^{\mathrm{W}}\boldsymbol{p}_{\mathrm{b,ref},xy,k} - {}^{\mathrm{W}}\boldsymbol{p}_{\mathrm{b,ref},xy,0}\big) \\
  {}^{\mathrm{W}}p_{\mathrm{b,ext},z,k} = {}^{\mathrm{W}}p_{\mathrm{b,ref},z,k} + (\lambda_{\mathrm{h}}-1)h_{\mathrm{jump},0}\beta_{\mathrm{jump},k} + (\lambda_{\mathrm{stand}}-1)h_{\mathrm{stand},0}\beta_{\mathrm{stand},k} \\
  \beta_{\mathrm{jump},k} = 3u_k^2 - 2u_k^3 \\
  u_k = \clip\!\left(\frac{{}^{\mathrm{W}}p_{\mathrm{b,ref},z,k}-{}^{\mathrm{W}}p_{\mathrm{b,ref},z,0}}{h_{\mathrm{jump},0}},\,0,\,1\right) \\
  \beta_{\mathrm{stand},k} = \clip\!\left(\frac{{}^{\mathrm{W}}p_{\mathrm{b,ref},z,k}-{}^{\mathrm{W}}p_{\mathrm{b,ref},z,0}}{h_{\mathrm{stand},0}-{}^{\mathrm{W}}p_{\mathrm{b,ref},z,0}},\,0,\,1\right)
\end{gathered}
\end{equation}
The cubic Hermite map $\beta_{\mathrm{jump},k}$ is $C^1$-continuous with zero endpoint derivatives, preventing velocity discontinuities across crouch, flight, and landing transitions.
Base yaw orientation is modulated around the world $z$-axis by $\lambda_\vartheta$:
\begin{equation}
  \boldsymbol{R}_{\mathrm{sb,ext},k} = \boldsymbol{R}_z(\Delta\psi_k)\,\boldsymbol{R}_{\mathrm{sb,ref},k}, \qquad \Delta\psi_k = (\lambda_\vartheta - 1)\psi_{\mathrm{ref},k}
\end{equation}
For jumping skills, joint angles retain the nominal crouch and landing kinematics, $\boldsymbol{q}_{\mathrm{j,ext},k}=\boldsymbol{q}_{\mathrm{j,ref},k}$.
For bipedal handstands and wheelstands, translating the base height without adapting stance-leg joint angles causes wheel-ground penetration or detachment.
To avoid expensive online iterative IK during parallel training, we combine offline precomputation with online linear interpolation.
Offline, we discretize the bipedal height range into $n_{\mathrm{grid}}$ evenly spaced levels and iteratively update the hip, thigh, and knee angles $\boldsymbol{q}_{\mathrm{leg},i}\in\mathbb{R}^{3\times 1}$ of each stance leg via damped least-squares IK, warm-started from the preceding frame, so that each stance wheel remains anchored on the ground:
\begin{equation}
  \boldsymbol{q}_{\mathrm{leg},i} \leftarrow \clip\!\Big(\boldsymbol{q}_{\mathrm{leg},i} + {}^{\mathrm{W}}\boldsymbol{J}_{\mathrm{f},i}^{\mathrm{T}}\big({}^{\mathrm{W}}\boldsymbol{J}_{\mathrm{f},i}{}^{\mathrm{W}}\boldsymbol{J}_{\mathrm{f},i}^{\mathrm{T}} + \varepsilon_{\mathrm{ik}}\mathbb{I}_3\big)^{-1}\big({}^{\mathrm{W}}\boldsymbol{p}_{\mathrm{w},i,\mathrm{ref},k} - {}^{\mathrm{W}}\boldsymbol{p}_{\mathrm{w},i}\big),\; \boldsymbol{q}_{\mathrm{leg,min},i},\; \boldsymbol{q}_{\mathrm{leg,max},i}\Big)
\end{equation}
During online training, we locate the two bracketing grid levels around the sampled target height $h_{\mathrm{stand}}$ and interpolate the joint angle reference linearly with weight $\eta_{\mathrm{h}}\in[0,1]$:
\begin{equation}
  \boldsymbol{q}_{\mathrm{j,ext},k} = (1-\eta_{\mathrm{h}})\boldsymbol{q}_{\mathrm{j,low},k} + \eta_{\mathrm{h}}\boldsymbol{q}_{\mathrm{j,high},k}
\end{equation}

\textit{2) Velocity-level augmentation.}
To preserve exact kinematic consistency between poses and velocities without high-frequency finite-difference noise, we differentiate the pose augmentation equations analytically to obtain augmented base linear and angular velocities:
\begin{equation}
\begin{cases}
  {}^{\mathrm{W}}\boldsymbol{v}_{\mathrm{b,ext},xy,k} = \lambda_{\mathrm{d}}{}^{\mathrm{W}}\boldsymbol{v}_{\mathrm{b,ref},xy,k} \\
  {}^{\mathrm{W}}v_{\mathrm{b,ext},z,k} = {}^{\mathrm{W}}v_{\mathrm{b,ref},z,k} + (\lambda_{\mathrm{h}}-1)h_{\mathrm{jump},0}\dot{\beta}_{\mathrm{jump},k} + (\lambda_{\mathrm{stand}}-1)h_{\mathrm{stand},0}\dot{\beta}_{\mathrm{stand},k} \\
  \dot{\beta}_{\mathrm{jump},k} = \dfrac{6u_k(1-u_k)}{h_{\mathrm{jump},0}}\,{}^{\mathrm{W}}v_{\mathrm{b,ref},z,k}, \qquad
  \dot{\beta}_{\mathrm{stand},k} = \begin{cases}
    \dfrac{{}^{\mathrm{W}}v_{\mathrm{b,ref},z,k}}{h_{\mathrm{stand},0}-{}^{\mathrm{W}}p_{\mathrm{b,ref},z,0}}, & 0 < \beta_{\mathrm{stand},k} < 1 \\
    0, & \text{otherwise}
  \end{cases}
\end{cases}
\end{equation}
\begin{equation}
\begin{cases}
  {}^{\mathrm{W}}\boldsymbol{\omega}_{\mathrm{b,ext},k} = \boldsymbol{R}_z(\Delta\psi_k){}^{\mathrm{W}}\boldsymbol{\omega}_{\mathrm{b,ref},k} + (\lambda_\vartheta - 1)\dot{\psi}_{\mathrm{ref},k}\boldsymbol{e}_3 \\
  \dot{\psi}_{\mathrm{ref},k} = {}^{\mathrm{W}}\omega_{\mathrm{b,ref},z,k} - \dfrac{{}^{\mathrm{W}}n_{x,z,k}\big({}^{\mathrm{W}}\boldsymbol{\omega}_{\mathrm{b,ref},xy,k}^{\mathrm{T}}\,{}^{\mathrm{W}}\boldsymbol{n}_{x,xy,k}\big)}{\max\!\big(\|{}^{\mathrm{W}}\boldsymbol{n}_{x,xy,k}\|_2^2,\, \varepsilon_\psi\big)}
\end{cases}
\end{equation}
where ${}^{\mathrm{W}}\boldsymbol{n}_{x,xy,k}$ and ${}^{\mathrm{W}}n_{x,z,k}$ are the horizontal and vertical components of the nominal base $x$-axis unit vector in the world frame, and $\varepsilon_\psi>0$ prevents division by zero.
Joint velocities remain unchanged for jumps, $\dot{\boldsymbol{q}}_{\mathrm{j,ext},k} = \dot{\boldsymbol{q}}_{\mathrm{j,ref},k}$, and are linearly interpolated from precomputed grid trajectories using the same weight $\eta_{\mathrm{h}}$ for bipedal motions, $\dot{\boldsymbol{q}}_{\mathrm{j,ext},k} = (1-\eta_{\mathrm{h}})\dot{\boldsymbol{q}}_{\mathrm{j,low},k} + \eta_{\mathrm{h}}\dot{\boldsymbol{q}}_{\mathrm{j,high},k}$.
Forward kinematics then reconstructs world-frame poses and velocities for all tracked bodies $i\in\mathcal{B}$, producing $\boldsymbol{m}_{\mathrm{ext},k}$; fixed-trajectory tasks directly take $\boldsymbol{m}_{\mathrm{ext},k}=\boldsymbol{m}_{\mathrm{ref},k}$.

\subsection{Temporal Motion Imitation via an Online Differentiable World Model}

Model-free reinforcement learning methods such as PPO rely solely on scalar returns for gradient estimation and exhibit low sample efficiency on long-horizon multi-skill agile tracking.
Building on short-horizon analytic policy-gradient optimization~\cite{xu2022shac} and online differentiable world-model imitation~\cite{liao2026supermimic}, we use one shared training framework and policy architecture to train fixed-trajectory and continuous command-adjustable imitation policies.

\textit{1) Policy inputs, outputs, and network architecture.}
The control policy relies strictly on proprioceptive measurements.
The observation vector $\boldsymbol{o}_k$ at step $k$ is defined as:
\begin{equation}
  \boldsymbol{o}_k = \begin{bmatrix} (\boldsymbol{q}_{\mathrm{j},k}-\boldsymbol{q}_{\mathrm{j},0})^{\mathrm{T}} & \dot{\boldsymbol{q}}_{\mathrm{j},k}^{\mathrm{T}} & {}^{\mathrm{B}}\boldsymbol{\omega}_{\mathrm{b},k}^{\mathrm{T}} & {}^{\mathrm{B}}\boldsymbol{g}_k^{\mathrm{T}} & \boldsymbol{a}_{k-1}^{\mathrm{T}} & \boldsymbol{e}_{\mathrm{6D},k}^{\mathrm{T}} \end{bmatrix}^{\mathrm{T}}
\end{equation}
where $\boldsymbol{q}_{\mathrm{j},0}\in\mathbb{R}^{n\times 1}$ is the nominal standing joint configuration, ${}^{\mathrm{B}}\boldsymbol{\omega}_{\mathrm{b},k}, {}^{\mathrm{B}}\boldsymbol{g}_k \in \mathbb{R}^{3\times 1}$ are the body-frame angular velocity and projected unit gravity vector, and $\boldsymbol{a}_{k-1}\in\mathbb{R}^{n\times 1}$ is the previous policy action.
The orientation error $\boldsymbol{e}_{\mathrm{6D},k}\in\mathbb{R}^{6\times 1}$ stacks the first two columns of $\boldsymbol{R}_{\mathrm{sb},k}^{\mathrm{T}}\boldsymbol{R}_{\mathrm{sb,ext},k}$.
Stacking $n_{\mathrm{h}}$ consecutive frames forms the history observation $\boldsymbol{o}_{\mathrm{hist},k} = [\boldsymbol{o}_{k-n_{\mathrm{h}}+1}^{\mathrm{T}}\;\cdots\;\boldsymbol{o}_k^{\mathrm{T}}]^{\mathrm{T}}$.
To preview upcoming motion transitions without requiring world-frame state estimation at deployment, we express the next $n_{\mathrm{f}}$ reference frames in the local heading frame and concatenate them with $\boldsymbol{c}_{\mathrm{tar}}$ to form $\boldsymbol{m}_{\mathrm{tar},k}$, omitting $\boldsymbol{c}_{\mathrm{tar}}$ with $n_{\mathrm{tar}}=0$ for fixed-trajectory tasks:
\begin{equation}
\begin{gathered}
  \boldsymbol{m}_{\mathrm{tar},k} = \begin{bmatrix} \tilde{\boldsymbol{m}}_{\mathrm{ext},k+1}^{\mathrm{T}} & \cdots & \tilde{\boldsymbol{m}}_{\mathrm{ext},k+n_{\mathrm{f}}}^{\mathrm{T}} & \boldsymbol{c}_{\mathrm{tar}}^{\mathrm{T}} \end{bmatrix}^{\mathrm{T}} \\
  \tilde{\boldsymbol{m}}_{\mathrm{ext},k+l} = \begin{bmatrix} \Delta\boldsymbol{p}_{\mathrm{b},k+l}^{\mathrm{T}} & \boldsymbol{r}_{\mathrm{6D},k+l}^{\mathrm{T}} & {}^{\mathrm{B}}\boldsymbol{v}_{\mathrm{b,ext},k+l}^{\mathrm{T}} & {}^{\mathrm{B}}\boldsymbol{\omega}_{\mathrm{b,ext},k+l}^{\mathrm{T}} & \boldsymbol{q}_{\mathrm{j,ext},k+l}^{\mathrm{T}} & \dot{\boldsymbol{q}}_{\mathrm{j,ext},k+l}^{\mathrm{T}} \end{bmatrix}^{\mathrm{T}}
\end{gathered}
\end{equation}
where $\Delta\boldsymbol{p}_{\mathrm{b},k+l}\in\mathbb{R}^{3\times 1}$ and $\boldsymbol{r}_{\mathrm{6D},k+l}\in\mathbb{R}^{6\times 1}$ denote the base displacement and 6D orientation of frame $k+l$ relative to frame $k$ in the heading frame of step $k$.
All 16 joints use position PD control, combining a base joint target $\boldsymbol{q}_{\mathrm{base},k}$, encoder zero offset $\Delta\boldsymbol{q}_{\mathrm{j},0}$, and the scaled policy residual $\boldsymbol{a}_k \sim \pi_{\boldsymbol{\Theta}_\pi}(\boldsymbol{a}_k \mid \boldsymbol{o}_{\mathrm{hist},k}, \boldsymbol{m}_{\mathrm{tar},k})$:
\begin{equation}
  \boldsymbol{q}_{\mathrm{j,d},k} = \boldsymbol{q}_{\mathrm{base},k} + \Delta\boldsymbol{q}_{\mathrm{j},0} + \boldsymbol{s}_{\mathrm{a}} \odot \boldsymbol{a}_k
\end{equation}
where $\boldsymbol{s}_{\mathrm{a}}\in\mathbb{R}^{n\times 1}$ is the action scale vector and $\odot$ denotes element-wise multiplication.
For all leg joints and for the wheel joints of the continuous command-adjustable policy, $\boldsymbol{q}_{\mathrm{base},k}$ equals the nominal standing configuration $\boldsymbol{q}_{\mathrm{j},0}$.
For the four wheel joints of the fixed-trajectory composite policy, which includes long-distance rolling over tens of radians, $\boldsymbol{q}_{\mathrm{base},k}$ uses the current-frame velocity-feedforward reference $\boldsymbol{q}_{\mathrm{w,ref},k} + (k_{\mathrm{d,w}}/k_{\mathrm{p,w}})\dot{\boldsymbol{q}}_{\mathrm{w,ref},k}$ with wheel PD gains $k_{\mathrm{p,w}}$ and $k_{\mathrm{d,w}}$ so that policy actions remain bounded across large cumulative wheel rotations.

During training, the simulator supplies the full state $\boldsymbol{s}_k = [{}^{\mathrm{W}}\boldsymbol{p}_{\mathrm{b},k}^{\mathrm{T}}\;\; \boldsymbol{q}_{\mathrm{q},k}^{\mathrm{T}}\;\; {}^{\mathrm{W}}\boldsymbol{v}_{\mathrm{b},k}^{\mathrm{T}}\;\; {}^{\mathrm{W}}\boldsymbol{\omega}_{\mathrm{b},k}^{\mathrm{T}}\;\; \boldsymbol{q}_{\mathrm{j},k}^{\mathrm{T}}\;\; \dot{\boldsymbol{q}}_{\mathrm{j},k}^{\mathrm{T}}]^{\mathrm{T}} \in \mathbb{R}^{45\times 1}$, where $\boldsymbol{q}_{\mathrm{q},k}\in\mathbb{R}^{4\times 1}$ is the base unit quaternion, together with the dynamics randomization vector $\boldsymbol{\xi} = [\mu\;\; \Delta\boldsymbol{q}_{\mathrm{j},0}^{\mathrm{T}}\;\; \Delta\boldsymbol{p}_{\mathrm{com}}^{\mathrm{T}}]^{\mathrm{T}} \in \mathbb{R}^{20\times 1}$ covering ground friction $\mu$, 16-dimensional encoder zero offsets $\Delta\boldsymbol{q}_{\mathrm{j},0}$, and 3D center-of-mass shift $\Delta\boldsymbol{p}_{\mathrm{com}}$.
Both vectors serve exclusively as privileged inputs to the online differentiable world model $\hat{\boldsymbol{s}}_{k+1} = \mathcal{F}_{\boldsymbol{\Theta}_{\mathrm{w}}}(\boldsymbol{s}_k, \boldsymbol{a}_k, \boldsymbol{\xi})$ and asymmetric value network $V_{\boldsymbol{\Theta}_{\mathrm{v}}}$.
The world model is calibrated online via the multi-step prediction loss $\mathcal{L}_{\mathrm{wm}}(\boldsymbol{\Theta}_{\mathrm{w}}) = \mathbb{E}[\sum_{l=1}^{n_{\mathrm{w}}}\|\boldsymbol{e}_{\mathrm{s}}(\hat{\boldsymbol{s}}_{k+l}, \boldsymbol{s}_{k+l})\|_2^2]$.
The policy $\pi_{\boldsymbol{\Theta}_\pi}$ cascades a policy encoder that compresses $\boldsymbol{m}_{\mathrm{tar},k}$ into a latent code $\boldsymbol{z}_k\in\mathbb{R}^{32\times 1}$ with a policy decoder, and backpropagates analytical gradients through $n_{\mathrm{im}}$-step imagined rollouts to maximize the short-horizon objective:
\begin{equation}
  J_\pi(\boldsymbol{\Theta}_\pi) = \mathbb{E}\!\left[\sum_{l=0}^{n_{\mathrm{im}}-1}\gamma_l\varrho_l r_l + \gamma_{n_{\mathrm{im}}}\varrho_{n_{\mathrm{im}}} V_{\boldsymbol{\Theta}_{\mathrm{v}}}(\hat{\boldsymbol{s}}_{n_{\mathrm{im}}}, \boldsymbol{m}_{\mathrm{tar},n_{\mathrm{im}}}, \boldsymbol{\xi})\right], \qquad
  \varrho_l = \prod_{i=0}^{l-1}(1 - d_{\mathrm{term},i})
\end{equation}
The value network alternates updates using generalized advantage estimation targets $\hat{G}_{\lambda,l}$ and a value-gradient consistency loss $\mathcal{L}_{\mathrm{gc}}(\boldsymbol{\Theta}_{\mathrm{v}})$.
Network hidden dimensions and activations are configured as follows: the world model $\mathcal{F}_{\boldsymbol{\Theta}_{\mathrm{w}}}$ uses 1024--1024--1024 with LayerNorm, SiLU, and a linear output; the policy encoder uses 2048--1024--512--256 with ELU and a tanh output; the policy decoder uses 2048--1024--512--256 with ELU and a linear output; and the value network $V_{\boldsymbol{\Theta}_{\mathrm{v}}}$ uses 256--128 with ELU and a linear output.
Only the policy encoder and decoder are retained for deployment.

\textit{2) Reward design, early termination, and domain randomization.}
Because online motion augmentation embeds $\boldsymbol{c}_{\mathrm{tar}}$ directly into $\boldsymbol{m}_{\mathrm{ext},k}$, both policies use the reward formulation in Table~\ref{tab:imitation_rewards}; for the continuous command-adjustable policy, the base position tracking weight is increased from $0.5$ to $1.5$ and a smooth wheel-contact and anti-slip reward term with weight $0.8$ is activated to tighten jump landing accuracy and suppress stance wheel drift, whereas the fixed-trajectory policy keeps weight $0.0$ on that term to permit active wheeled rolling.
Rigid-body position and orientation tracking errors align the reference to the current base horizontal position and yaw before differencing so that global drift does not corrupt leg imitation.
To detect tipping reliably across large-pitch bipedal stances, we construct a continuously differentiable early-termination probability $d_{\mathrm{term},k}$ from base height deviation $e_{z,k}$ and body-frame 3D gravity projection error $e_{\mathrm{tilt},k}$:
\begin{equation}
\begin{cases}
  d_{\mathrm{term},k} = 1 - \left(1 - \sigmoid\!\left(\dfrac{e_{z,k}-\bar{e}_z}{\tau_z}\right)\right)\left(1 - \sigmoid\!\left(\dfrac{e_{\mathrm{tilt},k}-\bar{e}_{\mathrm{tilt}}}{\tau_{\mathrm{tilt}}}\right)\right) \\
  e_{z,k} = \big|{}^{\mathrm{W}}p_{\mathrm{b,ext},z,k} - {}^{\mathrm{W}}p_{\mathrm{b},z,k}\big|, \quad
  e_{\mathrm{tilt},k} = \big\|{}^{\mathrm{B}}\boldsymbol{g}_{\mathrm{ext},k} - {}^{\mathrm{B}}\boldsymbol{g}_k\big\|_2, \quad
  {}^{\mathrm{B}}\boldsymbol{g}_{\mathrm{ext},k} = -\boldsymbol{R}_{\mathrm{sb,ext},k}^{\mathrm{T}}\boldsymbol{e}_3
\end{cases}
\end{equation}
where $\bar{e}_z$ and $\bar{e}_{\mathrm{tilt}}$ are termination thresholds and $\tau_z, \tau_{\mathrm{tilt}}>0$ are smoothing scales.
Training combines reference state initialization, adaptive clip sampling, and domain randomization.
We sample wheel-ground friction uniformly in $[0.3, 1.2]$, encoder zero offsets in $[-0.01, 0.01]\,\mathrm{rad}$, and center-of-mass shifts in $[-0.03, 0.03]\,\mathrm{m}$ along $x$ and $[-0.02, 0.02]\,\mathrm{m}$ along $y$ and $z$.
Additive observation noise of $\pm 0.01\,\mathrm{rad}$ on joint angles, $\pm 0.5\,\mathrm{rad/s}$ on joint velocities, $\pm 0.2\,\mathrm{rad/s}$ on base angular velocity, and $\pm 0.05$ on gravity projection and orientation errors is injected to improve closed-loop robustness.

\begin{table}[htbp]
\centering
\caption{Reward terms and weights for the fixed-trajectory composite policy and continuous command-adjustable policy, where $c_{\mathrm{sim},i,k}=\sigmoid((z_{\mathrm{ct}}-{}^{\mathrm{W}}p_{\mathrm{w},i,z,k})/\kappa_{\mathrm{ct}})$ and $c_{\mathrm{ref},i,k}\in\{0,1\}$ denote simulated and reference wheel contact indicators.}
\label{tab:imitation_rewards}
\setlength{\tabcolsep}{4.0pt}
\begin{tabular}{@{}llc@{}}
\toprule
\textbf{Reward Term} & \textbf{Formulation} & \textbf{Fixed / Cmd} \\
\midrule
Base position & $\exp\!\big(-\|{}^{\mathrm{W}}\boldsymbol{p}_{\mathrm{b,ext},k}-{}^{\mathrm{W}}\boldsymbol{p}_{\mathrm{b},k}\|_2^2/\sigma_{\mathrm{rp}}^2\big)$ & $0.5$ / $1.5$ \\
Base orientation & $\exp\!\big(-\|\mathrm{Log}_{SO(3)}(\boldsymbol{R}_{\mathrm{sb,ext},k}^{\mathrm{T}}\boldsymbol{R}_{\mathrm{sb},k})\|_2^2/\sigma_{\mathrm{rR}}^2\big)$ & $0.5$ / $0.5$ \\
Body position & $\exp\!\big(-\frac{1}{|\mathcal{B}|}\sum_{i\in\mathcal{B}}\|{}^{\mathrm{W}}\tilde{\boldsymbol{p}}_{i,\mathrm{ext},k}-{}^{\mathrm{W}}\boldsymbol{p}_{i,k}\|_2^2/\sigma_{\mathrm{bp}}^2\big)$ & $1.0$ / $1.0$ \\
Body orientation & $\exp\!\big(-\frac{1}{|\mathcal{B}|}\sum_{i\in\mathcal{B}}\|\mathrm{Log}_{SO(3)}(\tilde{\boldsymbol{R}}_{i,\mathrm{ext},k}^{\mathrm{T}}\boldsymbol{R}_{i,k})\|_2^2/\sigma_{\mathrm{bR}}^2\big)$ & $1.0$ / $1.0$ \\
Body linear vel. & $\exp\!\big(-\frac{1}{|\mathcal{B}|}\sum_{i\in\mathcal{B}}\|{}^{\mathrm{W}}\boldsymbol{v}_{i,\mathrm{ext},k}-{}^{\mathrm{W}}\boldsymbol{v}_{i,k}\|_2^2/\sigma_{\mathrm{bv}}^2\big)$ & $1.0$ / $1.0$ \\
Body angular vel. & $\exp\!\big(-\frac{1}{|\mathcal{B}|}\sum_{i\in\mathcal{B}}\|{}^{\mathrm{W}}\boldsymbol{\omega}_{i,\mathrm{ext},k}-{}^{\mathrm{W}}\boldsymbol{\omega}_{i,k}\|_2^2/\sigma_{\mathrm{b}\omega}^2\big)$ & $1.0$ / $1.0$ \\
Contact \& anti-slip & $\frac{1}{4}\sum_{i=0}^{3}\big[1-(c_{\mathrm{sim},i,k}-c_{\mathrm{ref},i,k})^2+c_{\mathrm{ref},i,k}\exp(-\|{}^{\mathrm{W}}\boldsymbol{v}_{\mathrm{w},i,xy,k}\|_2^2/\sigma_{\mathrm{slip}}^2)\big]$ & $0.0$ / $0.8$ \\
Action rate & $\|\boldsymbol{a}_k - \boldsymbol{a}_{k-1}\|_2^2$ & $-0.1$ / $-0.1$ \\
Joint limits & $\sum_{j=1}^{n}\big(\max(q_{\mathrm{j},j,k}-q_{j,\max},0)+\max(q_{j,\min}-q_{\mathrm{j},j,k},0)\big)$ & $-2.0$ / $-2.0$ \\
\bottomrule
\end{tabular}
\end{table}

\section{Experimental Validation and Analysis}

\subsection{Experimental Platform and Setup}

All trajectory optimization and closed-loop imitation evaluations are conducted in simulation using the rigid-body model of our custom compact wheeled-quadruped robot ZW1.
The model has a total mass of $18.06\,\mathrm{kg}$, a nominal standing height of $0.410\,\mathrm{m}$, wheel radius $r_{\mathrm{w}}=0.075\,\mathrm{m}$, and nominal friction coefficient $\mu=0.6$.
The 12 leg joints are modeled after RS06 actuators with a 48\,V peak torque of $36\,\mathrm{N}\cdot\mathrm{m}$ and an optimization safety limit of $28.8\,\mathrm{N}\cdot\mathrm{m}$.
The 4 wheel hubs are modeled after RS02 actuators with a 48\,V peak torque of $17\,\mathrm{N}\cdot\mathrm{m}$ and a safety limit of $13.6\,\mathrm{N}\cdot\mathrm{m}$; all joint speeds are bounded at $30\,\mathrm{rad/s}$.
Offline whole-body TO runs deterministically on a single CPU thread using IPOPT with the HSL MA27 linear solver and a callback-based feasible early-stopping criterion: a solve stops once primal infeasibility satisfies $\varepsilon_{\mathrm{pr}}\le 1.5\times 10^{-4}$ and relative objective change stays within $2\times 10^{-3}$ for 4 consecutive iterations, without checking dual residuals, with the minimum iteration floor disabled across all ablations and a 350-iteration cap.
Throughout Section 5.2, a task is counted as converged when it satisfies these feasibility and objective-stability stopping criteria before the 350-iteration cap.
Imitation learning runs in GPU-parallel MuJoCo simulation on a single NVIDIA RTX 4090 GPU at a $50\,\mathrm{Hz}$ control rate with $\Delta t_{\mathrm{ctrl}}=0.02\,\mathrm{s}$, $n_{\mathrm{h}}=10$, $n_{\mathrm{f}}=10$, $n_{\mathrm{w}}=8$, $n_{\mathrm{im}}=32$, and $n_{\mathrm{grid}}=5$.
Using this shared framework, we train two separate 12,000-iteration main policies: one covering the 8 continuous command-adjustable skills and another covering the 3 fixed-trajectory composite skills; all controlled ablation policies use an identical 8,000-iteration budget.
Unless noted otherwise, closed-loop evaluations run 8 MuJoCo rollouts per tested command setting under nominal noise-free dynamics, and a rollout counts as successful if it completes the full reference horizon without triggering early failure termination.

\subsection{Motion Generation Experiments}

\subsubsection{Ablation of Unified-Weight Multi-Motion Generation}

\begin{figure}[htbp]
\centering
\includegraphics[width=\textwidth]{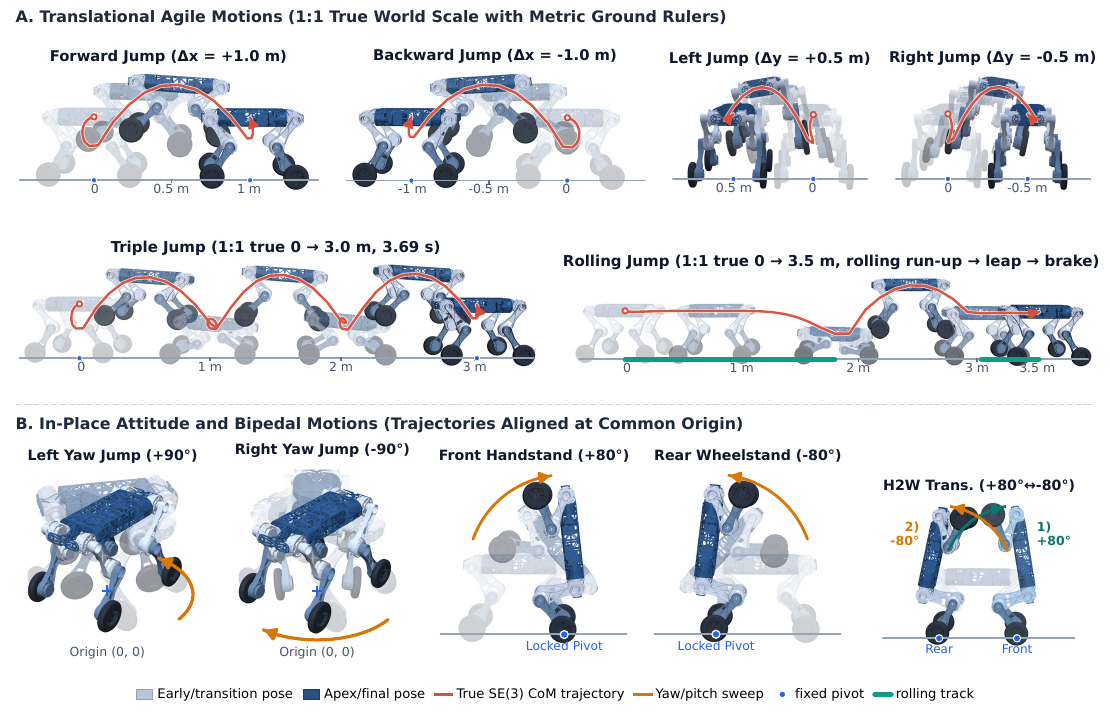}
\caption{All 11 agile motions generated for ZW1 under a single frozen weight set, rendered at 1:1 true world scale. Progressive opacity indicates temporal evolution. (A) Translational motions are shown with metric ground rulers, true $SE(3)$ center-of-mass trajectories in red, and $\mathrm{rolling}$ ground segments in teal. (B) In-place attitude and bipedal motions are aligned at the common origin $(0,0)$, with orange and teal arcs indicating in-place yaw and $\pm 80^\circ$ pitch rotations about blue $\mathrm{fixed}$ locked-wheel pivots.}
\label{fig:to_motions_strobe}
\end{figure}

Under a single frozen set of normalized cost weights and constraints, the proposed TO method converges reliably on all 11 agile motions in 24.03\,s total solve time and 655 total iterations.
Every generated trajectory exhibits zero violations of the 16-DOF 48\,V derated motor T--N envelope and a maximum wheel-ground penetration error below $0.05\,\mathrm{mm}$.
Figure~\ref{fig:to_motions_strobe} visualizes all 11 motions at 1:1 true spatial scale, spanning in-place omnidirectional jumps, continuous multi-hop jumping, pure-rolling run-up leaps, and $\pm 80^\circ$ bipedal balance transitions.
To isolate why a single weight set generalizes across heterogeneous skills, we perform single-factor ablations under unbiased single-thread stopping across three configurations.
Scheme A is the full method with both physical quantity normalization and tri-state contact modes.
Scheme B removes physical quantity normalization by disabling the dynamics row scaling $\boldsymbol{D}_{\mathrm{scale}}$ in~\eqref{eq:unified_nlp} and the torque, angle, and force normalization factors in~\eqref{eq:base_cost}.
Scheme C models all stance wheels using $\mathrm{rolling}$ constraints without distinguishing $\mathrm{fixed}$ from $\mathrm{rolling}$, reflecting standard wheeled-legged TO practice.
Table~\ref{tab:to_unified_ablation} summarizes the results across all 11 tasks.

\begin{table}[htbp]
\centering
\caption{Single-factor ablation of physical quantity normalization and tri-state contact modes across all 11 agile motions. Solve time is in seconds, $|\dot{q}_{\mathrm{wh}}|_{\max}$ is peak wheel angular speed in $\mathrm{rad/s}$, and $\varepsilon_{\mathrm{pr}}$ is peak primal constraint violation in units of $10^{-5}$ for converged solves or actual residual at the 350-iteration cap for failed solves (NC). The Total row reports total solve time and iterations alongside convergence count and peak wheel speed across the 10 non-rolling motions.}
\label{tab:to_unified_ablation}
\setlength{\tabcolsep}{3.4pt}
\begin{tabular}{@{}lc cc cc cc@{}}
\toprule
\multirow{2}{*}{\textbf{Motion Task}} & \textbf{$T/K$} & \multicolumn{2}{c}{\textbf{Scheme A: Full}} & \multicolumn{2}{c}{\textbf{Scheme B: No Norm.}} & \multicolumn{2}{c}{\textbf{Scheme C: All-Rolling}} \\
\cmidrule(lr){3-4} \cmidrule(lr){5-6} \cmidrule(lr){7-8}
 & s / node & Time/Iter & $|\dot{q}_{\mathrm{wh}}|_{\max}/\varepsilon_{\mathrm{pr}}$ & Time/Iter & $|\dot{q}_{\mathrm{wh}}|_{\max}/\varepsilon_{\mathrm{pr}}$ & Time/Iter & $|\dot{q}_{\mathrm{wh}}|_{\max}/\varepsilon_{\mathrm{pr}}$ \\
\midrule
Forward Jump & 1.53/29 & 1.32/47 & 0.40/3.3 & 2.20/73 & 0.40/0.001 & 2.71/82 & 24.54/2.4 \\
Backward Jump & 1.53/29 & 1.53/55 & 0.40/2.1 & 2.15/69 & 0.40/14.8 & 3.36/99 & 23.46/7.3 \\
Left Jump & 1.40/27 & 1.31/50 & 0.09/12.6 & 1.08/41 & 0.06/6.4 & 1.47/52 & 18.90/9.5 \\
Right Jump & 1.40/27 & 1.32/51 & 0.09/0.16 & 1.08/42 & 0.06/4.2 & 2.07/74 & 18.63/0.06 \\
Left Yaw Jump & 1.30/25 & 0.61/26 & 0.15/3.6 & 1.19/47 & 0.12/0.02 & 2.31/77 & 20.70/1.6 \\
Right Yaw Jump & 1.30/25 & 0.62/26 & 0.13/2.8 & 1.23/49 & 0.13/0.25 & 1.60/59 & 21.11/0.91 \\
Triple Jump & 3.69/68 & 4.14/59 & 0.32/9.5 & 8.11/117 & 0.40/11.1 & 9.35/121 & 21.20/5.7 \\
Rolling Jump & 2.87/44 & 1.58/33 & 26.16/1.1 & 15.76/253 & 30.00/8.2 & 1.61/33 & 26.16/1.1 \\
Front Handstand & 3.60/25 & 1.94/70 & 0.00/1.4 & NC & 0.01/$6.4\!\times\!10^{-3}$ & 4.25/139 & 4.20/1.8 \\
Rear Wheelstand & 3.60/25 & 4.15/143 & 0.00/0.11 & NC & 0.01/$7.0\!\times\!10^{-4}$ & 5.13/159 & 4.48/1.9 \\
H2W Trans. & 6.90/47 & 5.52/95 & 0.00/0.80 & NC & 0.00/$9.1\!\times\!10^{-4}$ & 9.18/155 & 4.97/0.63 \\
\midrule
Total & --- & 24.03/655 & 11/11 / 0.40 & 70.67/1741 & 8/11 / 0.40 & 43.04/1050 & 11/11 / 24.54 \\
\bottomrule
\end{tabular}
\end{table}

Physical quantity normalization is essential for one fixed weight set to cover heterogeneous actuators and large-pitch attitudes.
As shown in Table~\ref{tab:to_unified_ablation}, removing normalization in Scheme B causes all three $\pm 80^\circ$ bipedal tasks to hit the 350-iteration limit without converging, lowering convergence from 11/11 to 8/11.
Among the converged tasks, solve time increases by 10.0$\times$ on the rolling jump from 1.58\,s to 15.76\,s as iterations grow from 33 to 253, and nearly doubles on the triple jump from 4.14\,s to 8.11\,s.
Cumulative solve time rises 2.94$\times$ from 24.03\,s to 70.67\,s.
Without scaling contact forces, leg and wheel torques, and joint travels to dimensionless quantities, a fixed objective loses numerical conditioning across short explosive jumps and longer large-pitch maneuvers.

Separating $\mathrm{fixed}$, $\mathrm{rolling}$, and $\mathrm{swing}$ modes affects both contact behavior and solve speed.
In Scheme C, treating every stance wheel as $\mathrm{rolling}$ still reaches 11/11 convergence, but raises total solve time by 79.1\% from 24.03\,s to 43.04\,s and total iterations from 655 to 1,050.
All 10 non-rolling skills also lose stationary braking: peak wheel speeds climb to 18.63--24.54\,rad/s during the 7 in-place jumps, turning them into rolling-assisted hops, and stance wheels drift at 4.20--4.97\,rad/s during the 3 bipedal motions whereas Scheme A maintains 0.00\,rad/s.

\subsubsection{Ablation of the \texorpdfstring{$SE(3)$}{SE(3)}-Manifold SRBD Warm-Start}

To quantify the individual contribution of each warm-start component, we evaluate four initialization schemes under identical weights, discrete grids, and unbiased single-thread termination.
Scheme A is the full method combining $SE(3)$-manifold SRBD force allocation, full-body residual correction, and RNEA torque initialization.
Scheme B removes residual correction and torque initialization while keeping $SE(3)$ SRBD force allocation, setting $\Delta{}^{\mathrm{W}}\boldsymbol{f}_{\mathrm{c},k}=\mathbf{0}$ and $\boldsymbol{\tau}_k^{(0)}=\mathbf{0}$.
Scheme C uses a small-angle ZYX Euler-angle SRBD warm-start with linear attitude interpolation, yaw-only inertia approximation, and neglected gyroscopic torque, without residual correction or torque initialization.
Scheme D removes the SRBD warm-start completely, adopting the default static initialization in~\cite{tsiatsianas2025comparative} with zero velocities, accelerations, and torques and uniform static gravity support ${}^{\mathrm{W}}f_{\mathrm{c},i,k,z} = mg / |\boldsymbol{C}_k|$.
Table~\ref{tab:to_warmstart_ablation} compares solve efficiency, optimality, and constraint accuracy across all 11 motions.

\begin{table}[htbp]
\centering
\caption{Ablation of SRBD warm-start configurations across all 11 agile motions under single-thread unbiased termination. Solve time is in seconds, $J^*$ is the final objective value, and $\varepsilon_{\mathrm{pr}}$ is the final peak primal constraint violation in units of $10^{-5}$. Warm-start computation itself takes only 1.0--2.6\,ms, and all four schemes achieve 11/11 convergence with zero 48\,V motor T--N violations. The Total row reports cumulative solve time, iterations, $\sum J^*$, and worst-case $\varepsilon_{\mathrm{pr}}$.}
\label{tab:to_warmstart_ablation}
\setlength{\tabcolsep}{1.8pt}
\begin{tabular}{@{}lc cc cc cc cc@{}}
\toprule
\multirow{2}{*}{\textbf{Motion}} & \textbf{$T/K$} & \multicolumn{2}{c}{\textbf{A: Full}} & \multicolumn{2}{c}{\textbf{B: No Corr.}} & \multicolumn{2}{c}{\textbf{C: Euler SRBD}} & \multicolumn{2}{c}{\textbf{D: No SRBD}} \\
\cmidrule(lr){3-4} \cmidrule(lr){5-6} \cmidrule(lr){7-8} \cmidrule(lr){9-10}
 & s/nd & Time/It & $J^*/\varepsilon_{\mathrm{pr}}$ & Time/It & $J^*/\varepsilon_{\mathrm{pr}}$ & Time/It & $J^*/\varepsilon_{\mathrm{pr}}$ & Time/It & $J^*/\varepsilon_{\mathrm{pr}}$ \\
\midrule
Fwd Jump & 1.53/29 & 1.32/47 & 1071.4/3.3 & 1.10/38 & 1076.4/9.8 & 1.17/41 & 1073.4/8.3 & 1.40/49 & 1071.7/5.6 \\
Back Jump & 1.53/29 & 1.53/55 & 1046.2/2.1 & 1.56/53 & 1046.1/1.1 & 1.47/51 & 1046.6/4.6 & 1.51/51 & 1046.1/0.85 \\
Left Jump & 1.40/27 & 1.31/50 & 1024.3/12.6 & 1.03/40 & 1024.2/0.22 & 1.02/40 & 1024.0/11.6 & 1.00/38 & 1024.0/6.5 \\
Right Jump & 1.40/27 & 1.32/51 & 1022.3/0.16 & 1.19/45 & 1022.0/11.1 & 1.22/47 & 1021.8/2.4 & 1.17/45 & 1021.9/5.1 \\
Yaw+ 90$^\circ$ & 1.30/25 & 0.61/26 & 587.5/3.6 & 0.68/28 & 587.6/1.4 & 0.62/26 & 587.5/1.9 & 0.61/26 & 587.6/3.1 \\
Yaw$-$ 90$^\circ$ & 1.30/25 & 0.62/26 & 588.9/2.8 & 0.64/27 & 589.1/0.90 & 0.79/33 & 589.0/1.1 & 0.62/27 & 589.0/4.5 \\
3-Hop & 3.69/68 & 4.14/59 & 3066.2/9.5 & 5.48/77 & 3062.0/1.7 & 4.20/62 & 3062.7/8.7 & 4.85/70 & 3063.7/7.4 \\
Roll Jump & 2.87/44 & 1.58/33 & 233.9/1.1 & 1.98/39 & 234.0/3.8 & 4.20/78 & 229.2/5.7 & 4.30/81 & 227.8/3.1 \\
Handst. & 3.60/25 & 1.94/70 & 63.6/1.4 & 4.19/151 & 58.5/0.41 & 4.13/139 & 59.0/0.48 & 4.74/167 & 60.0/0.18 \\
Wheelst. & 3.60/25 & 4.15/143 & 60.6/0.11 & 5.85/188 & 56.8/2.9 & 4.53/146 & 58.2/1.7 & 6.21/207 & 58.7/0.61 \\
H2W & 6.90/47 & 5.52/95 & 125.0/0.80 & 4.93/87 & 147.3/0.36 & 3.65/67 & 138.6/6.2 & 14.20/248 & 107.9/0.01 \\
\midrule
Total & 11/11 & 24.03/655 & 8889.8/12.6 & 28.62/773 & 8904.1/11.1 & 27.00/730 & 8890.1/11.6 & 40.62/1009 & 8858.6/7.4 \\
\bottomrule
\end{tabular}
\end{table}

Table~\ref{tab:to_warmstart_ablation} shows that Scheme A achieves the shortest total solve time of 24.03\,s and fewest total iterations at 655 while keeping total objective values $\sum J^*$ within 0.5\% across all four schemes and peak primal constraint violations at or below $1.3\times 10^{-4}$, with all trajectories satisfying 48\,V motor T--N constraints.
Compared with Scheme D without SRBD warm-starting at 40.62\,s and 1,009 iterations, Scheme A cuts solve time by 40.8\% for a 1.69$\times$ speedup and lowers iterations by 35.1\%, while the warm-start itself requires only 1.0--2.6\,ms.
Speedups concentrate on strongly nonlinear long-horizon and large-pitch skills: solve time drops by 63.3\% on the rolling jump from 4.30\,s to 1.58\,s, by 61.1\% on the handstand-to-wheelstand transition from 14.20\,s to 5.52\,s, by 59.1\% on the front handstand from 4.74\,s to 1.94\,s, by 33.2\% on the rear wheelstand from 6.21\,s to 4.15\,s, and by 14.6\% on the triple jump from 4.85\,s to 4.14\,s.
For short flat-base single jumps solving in 0.6--1.5\,s, differences across schemes stay within 0.1--0.3\,s.
Relative to Scheme B at 28.62\,s and 773 iterations, adding full-body residual correction and RNEA torque initialization reduces total time by another 16.0\% and total iterations by 15.3\%.
It cuts solve time by 53.7\% on the front handstand, 29.1\% on the rear wheelstand, and 24.5\% on the triple jump, whereas Scheme B terminated at a higher objective value than Scheme A on the handstand-to-wheelstand transition, 147.3 versus 125.0.

Compared with the small-angle Euler SRBD baseline in Scheme C at 27.00\,s and 730 iterations, the complete $SE(3)$ warm-start pipeline in Scheme A, which jointly changes attitude parameterization, inertia and gyroscopic terms, residual correction, and torque initialization, reduces total solve time by 11.0\% and iterations by 10.3\%.
Comparing Scheme B and Scheme C directly, both without residual correction or RNEA torque initialization, shows that $SE(3)$ SRBD alone lowers rolling jump time from 4.20\,s to 1.98\,s and reduces initial floating-base RNEA residual root-mean-square on the three $\pm 80^\circ$ bipedal tasks from 35.7--37.1 down to 27.7--28.9, which residual correction in Scheme A lowers further to 25.7--26.0.
Meanwhile, Scheme C stops earlier on the triple jump at 4.20 versus 5.48\,s and on the handstand-to-wheelstand transition at 3.65 versus 4.93\,s, resulting in total solve times of 28.62\,s for Scheme B and 27.00\,s for Scheme C.
On the handstand-to-wheelstand transition, however, Scheme C settles at a higher objective of 138.6 and a larger constraint violation of $6.2\times 10^{-5}$ than Scheme A at 125.0 and $8.0\times 10^{-6}$, while front handstand solve time rises from 1.94\,s in Scheme A to 4.13\,s in Scheme C.
Thus, the net 11.0\% total speedup over Euler SRBD comes from pairing the singularity-free $SE(3)$ representation with full-body residual correction and RNEA torque initialization rather than from $SE(3)$ kinematics alone.

\subsection{Imitation Learning Experiments}

\subsubsection{Training Convergence of Command-Adjustable and Fixed-Trajectory Tasks}

\begin{figure}[htbp]
\centering
\includegraphics[width=\textwidth]{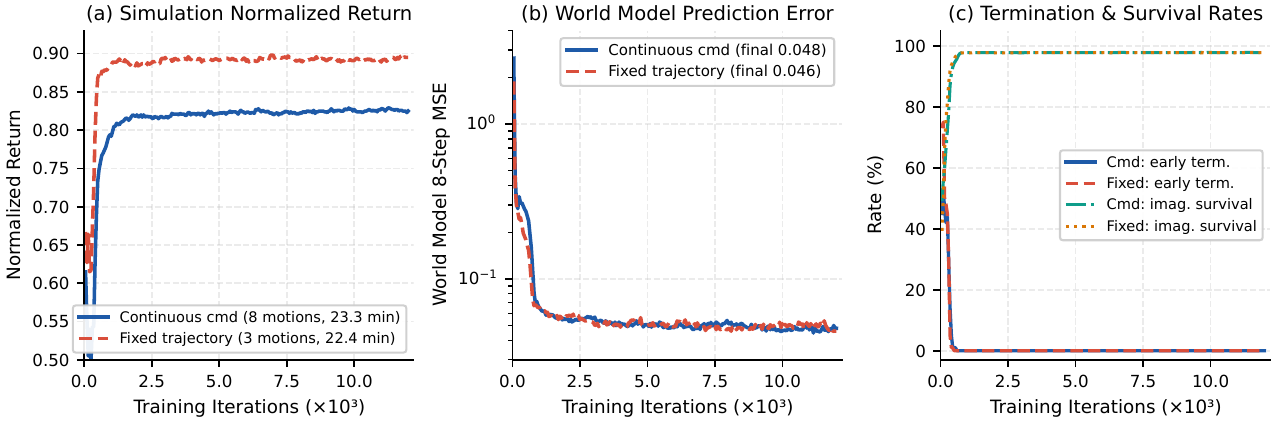}
\caption{Training convergence over 12,000 iterations for the continuous command-adjustable task covering 8 motions and the fixed-trajectory task covering 3 composite motions. (a) Simulation normalized episode return. (b) World model 8-step prediction mean squared error on a logarithmic vertical axis. (c) Early termination rate and imagination rollout survival rate.}
\label{fig:il_training_curves}
\end{figure}

Using the same online differentiable world-model framework, both the continuous command-adjustable task covering all 6 omnidirectional jumps and 2 bipedal skills and the fixed-trajectory task covering the rolling jump, handstand-to-wheelstand transition, and triple jump rise rapidly and stabilize without divergence on a single RTX 4090 GPU.
Figure~\ref{fig:il_training_curves} plots the training curves over 12,000 iterations for both tasks.

Both policies maintain a steady throughput near 9.4\,it/s, completing 12,000 iterations in 23.3\,min for continuous command adjustment and 22.4\,min for fixed-trajectory tracking.
Within the first 1,000 iterations, taking under 4\,min, the world model 8-step prediction error drops by nearly two orders of magnitude: from 2.663 to 0.065 on the command-adjustable task and from 1.880 to 0.066 on the fixed-trajectory task, while early termination falls from 45.0\% and 73.0\% to 0.0\%, imagination survival reaches 97.8\% and 97.7\%, and normalized returns reach 0.792 and 0.885.
By iteration 12,000, the 8-step prediction errors further decline to 0.048 and 0.046, imagination survival stays at 97.8\%, and normalized returns plateau at 0.825 and 0.895, with the lower steady return on the command-adjustable policy reflecting broader coverage over continuous scaling and height targets.
In closed-loop MuJoCo evaluation over 8 rollouts per motion on the 3 fixed-trajectory composite skills, the converged policy completes 100\% of rollouts under both nominal and full domain randomization conditions.
Normalized returns reach 0.969 for the rolling jump, 0.974 for the handstand-to-wheelstand transition, and 0.868 for the triple jump, with terminal position errors of 4.42\,cm, 2.06\,cm, and 6.20\,cm nominally and 5.91\,cm, 6.00\,cm, and 11.52\,cm under full domain randomization.

\subsubsection{Online Motion Augmentation versus Real-Time Online IK}

\begin{figure}[htbp]
\centering
\includegraphics[width=\textwidth]{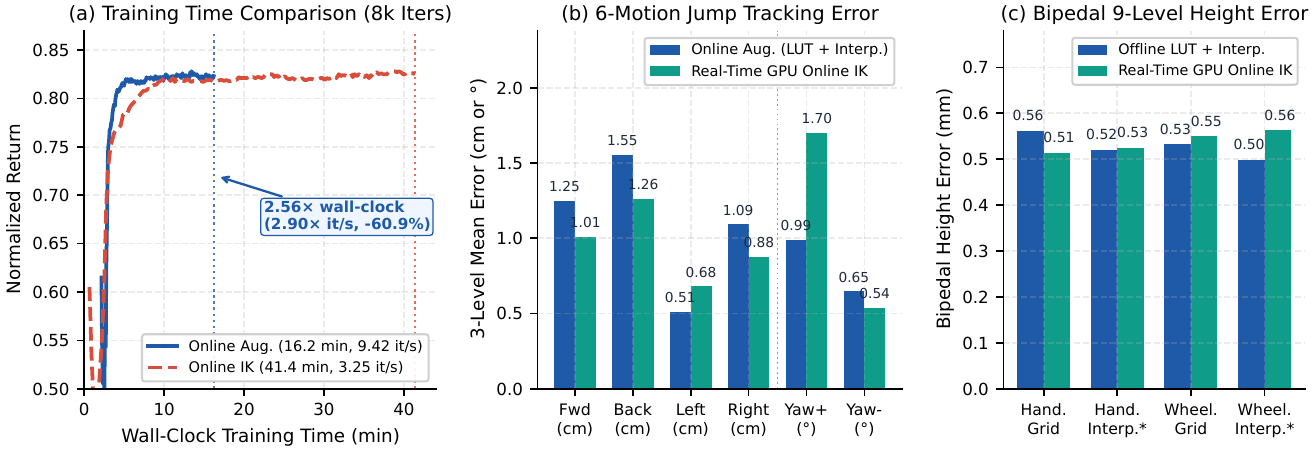}
\caption{Comparison of wall-clock training time and tracking accuracy between online motion augmentation and real-time GPU online iterative IK over 8,000 iterations. (a) Normalized episode return versus wall-clock training time. (b) Three-level mean primary error across all 6 omnidirectional jumps. (c) Steady bipedal height error on offline grid points and non-grid interpolated points marked with asterisks.}
\label{fig:il_aug_vs_ik}
\end{figure}

To quantify the accuracy and speed trade-offs between our online motion augmentation method and direct online kinematic solving, we compare both approaches under an identical 8,000-iteration training budget across all 6 omnidirectional jumps and 2 bipedal skills.
Method A pairs analytical jump scaling with our offline 5-level bipedal IK lookup table and online linear interpolation, whereas Method B executes 10-step damped least-squares iterative IK on the GPU at every simulation step for the bipedal stance legs.
Table~\ref{tab:il_aug_vs_ik} and Figure~\ref{fig:il_aug_vs_ik} present the end-to-end comparison.

\begin{table}[htbp]
\centering
\caption{Tracking accuracy and training efficiency comparison between online motion augmentation and real-time GPU online iterative IK across all 8 skills after 8,000 training iterations. Jump primary errors average 50\%, 75\%, and 100\% levels in cm or degrees, with apex height as the auxiliary error. Bipedal primary errors report steady height error in mm as overall 9-level mean, 5-point grid mean, and 4-point interpolated mean across $\Delta h\in[0,-8]\,\mathrm{cm}$, with pitch angle as the auxiliary error. Joint errors are in rad, and GPU memory usage is 7.6\,GB versus 7.4\,GB.}
\label{tab:il_aug_vs_ik}
\setlength{\tabcolsep}{3.0pt}
\begin{tabular}{@{}lc ccc ccc@{}}
\toprule
\multirow{2}{*}{\textbf{Motion Task}} & \multirow{2}{*}{\textbf{Eval.}} & \multicolumn{3}{c}{\textbf{Method A: Online Aug.}} & \multicolumn{3}{c}{\textbf{Method B: Online IK}} \\
\cmidrule(lr){3-5} \cmidrule(lr){6-8}
 & & Primary & Aux. & Joint/Ret. & Primary & Aux. & Joint/Ret. \\
\midrule
Forward Jump & 50/75/100\% & 1.25\,cm & 0.20\,cm & 0.276/0.906 & 1.01\,cm & 0.30\,cm & 0.259/0.907 \\
Backward Jump & 50/75/100\% & 1.55\,cm & 0.16\,cm & 0.264/0.905 & 1.26\,cm & 0.36\,cm & 0.262/0.906 \\
Left Jump & 50/75/100\% & 0.51\,cm & 0.26\,cm & 0.279/0.930 & 0.68\,cm & 0.68\,cm & 0.235/0.932 \\
Right Jump & 50/75/100\% & 1.09\,cm & 0.74\,cm & 0.269/0.929 & 0.88\,cm & 0.54\,cm & 0.246/0.931 \\
Left Yaw Jump & 50/75/100\% & 0.99$^\circ$ & 0.65\,cm & 0.151/0.950 & 1.70$^\circ$ & 0.80\,cm & 0.158/0.949 \\
Right Yaw Jump & 50/75/100\% & 0.65$^\circ$ & 0.78\,cm & 0.137/0.949 & 0.54$^\circ$ & 0.73\,cm & 0.142/0.948 \\
Handstand & 9-lvl (all/g/i) & 0.54/0.56/0.52\,mm & 1.86$^\circ$ & 0.203/0.972 & 0.52/0.51/0.53\,mm & 0.60$^\circ$ & 0.168/0.973 \\
Wheelstand & 9-lvl (all/g/i) & 0.52/0.53/0.50\,mm & 1.66$^\circ$ & 0.201/0.970 & 0.56/0.55/0.56\,mm & 0.36$^\circ$ & 0.172/0.973 \\
\midrule
Efficiency & 100\% succ. & \multicolumn{3}{c}{9.42\,it/s / 106.1\,ms/it / 16.2\,min} & \multicolumn{3}{c}{3.25\,it/s / 307.3\,ms/it / 41.4\,min} \\
\bottomrule
\end{tabular}
\end{table}

Table~\ref{tab:il_aug_vs_ik} and Figure~\ref{fig:il_aug_vs_ik} show that online motion augmentation achieves a 2.56$\times$ end-to-end wall-clock speedup over real-time GPU online IK over 8,000 iterations, reducing total runtime from 41.4\,min to 16.2\,min for a 60.9\% time saving.
In steady-state training, iteration throughput rises by 2.90$\times$ from 3.25 to 9.42\,it/s because real-time GPU iterative IK must solve damped least-squares updates across roughly $7.43\times 10^5$ parallel state frames per iteration, increasing iteration time from 106.1\,ms to 307.3\,ms; the difference between 2.56$\times$ wall-clock speedup and 2.90$\times$ steady-state throughput reflects fixed startup and compilation overhead.
A serial CPU MuJoCo IK implementation exceeds 18.65\,s per iteration and is impractical for large-scale training.
By contrast, the offline 5-level IK lookup table occupies 128.8\,KB with a maximum 3D interpolation error of 0.22\,mm, at nearly identical GPU memory usage of 7.6\,GB versus 7.4\,GB.
Both methods complete 100\% of evaluation rollouts across all 8 skills, with closely matched jump and bipedal height tracking: mean 3-level errors are 1.10\,cm versus 0.96\,cm on 4-way translational jumps, 0.82$^\circ$ versus 1.12$^\circ$ on in-place yaw jumps, and 0.46\,cm versus 0.57\,cm on jump apex height.
Bipedal steady height errors across all 9 levels measure 0.54\,mm versus 0.52\,mm on the front handstand and 0.52\,mm versus 0.56\,mm on the rear wheelstand, with no height-tracking loss on the 4 non-grid interpolated levels at 0.50--0.52\,mm.
As a trade-off for avoiding per-step IK solves, online augmentation exhibits larger bipedal base pitch error at 1.86$^\circ$ and 1.66$^\circ$ versus 0.60$^\circ$ and 0.36$^\circ$ under online IK, along with slightly larger bipedal joint error at 0.203 and 0.201\,rad versus 0.168 and 0.172\,rad, while episode returns remain within 0.003 at 0.972 and 0.970 versus 0.973 and 0.973.
Separately, offline geometric analysis shows that lowering the bipedal reference height by 8\,cm without IK adjustment induces up to 76.3\,mm of wheel-ground penetration.

\subsubsection{Continuous Command Tracking Precision and Impact on Nominal Accuracy}

\begin{figure}[htbp]
\centering
\includegraphics[width=0.94\textwidth]{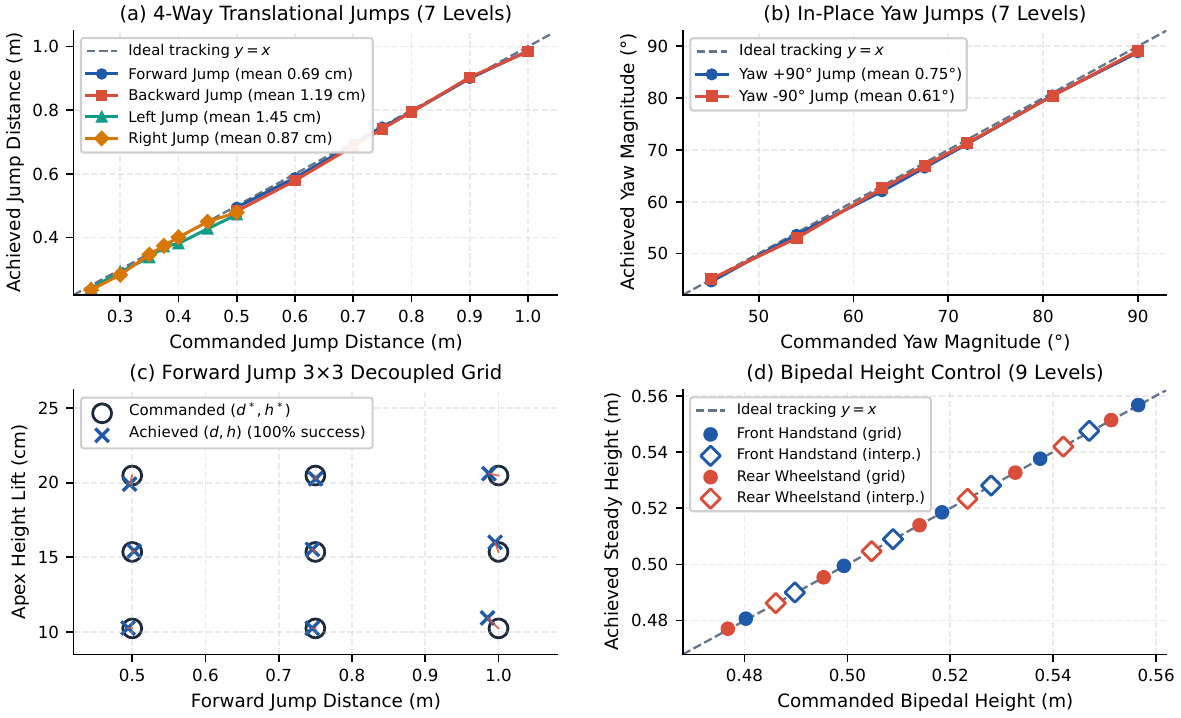}
\caption{Closed-loop command tracking linearity and 2D decoupled control accuracy across all 8 agile motions. (a) Seven-level distance tracking on 4-way translational jumps. (b) Seven-level yaw tracking on in-place left and right yaw jumps. (c) Forward jump $3\times 3$ decoupled distance and apex height grid. (d) Nine-level bipedal height tracking on front handstand and rear wheelstand, where filled circles mark offline IK grid points and open diamonds mark non-grid online interpolated points.}
\label{fig:il_cmd_sweep}
\end{figure}

Using the 12,000-iteration policy, we evaluate continuous command tracking across all 8 adjustable skills.
The 6 omnidirectional jumps are swept across 7 command levels from 50\% to 100\%, supplemented by a $3\times 3$ decoupled distance-by-height grid on the forward jump.
The 2 bipedal motions are swept across all 9 height levels over $\Delta h\in[0,-8]\,\mathrm{cm}$, comprising 5 offline grid points and 4 non-grid interpolated points.
Table~\ref{tab:il_cmd_sweep} and Figure~\ref{fig:il_cmd_sweep} report the closed-loop results.

\begin{table}[htbp]
\centering
\caption{Closed-loop tracking precision across all 8 continuous command-adjustable agile motions using the 12,000-iteration policy, evaluated over 8 MuJoCo rollouts per tested command setting, where success is defined as completing the full horizon without early failure termination.}
\label{tab:il_cmd_sweep}
\setlength{\tabcolsep}{4.5pt}
\begin{tabular}{@{}lccccc@{}}
\toprule
\textbf{Motion Task} & \textbf{Command Sweep Range} & \textbf{Success} & \textbf{Mean / Max Error} & \textbf{Rel. Err.} & \textbf{Auxiliary Mean Error} \\
\midrule
Forward Jump & 50\%--100\%, 7 levels & 100\% & 0.69 / 1.37\,cm & 0.96\% & Apex height 0.46\,cm \\
Backward Jump & 50\%--100\%, 7 levels & 100\% & 1.19 / 2.09\,cm & 1.78\% & Apex height 0.50\,cm \\
Left Jump & 50\%--100\%, 7 levels & 100\% & 1.45 / 2.78\,cm & 3.68\% & Apex height 0.50\,cm \\
Right Jump & 50\%--100\%, 7 levels & 100\% & 0.87 / 2.11\,cm & 2.54\% & Apex height 0.72\,cm \\
Left Yaw Jump & $45^\circ$--$90^\circ$, 7 levels & 100\% & 0.75$^\circ$ / 1.18$^\circ$ & 1.10\% & Apex height 0.74\,cm \\
Right Yaw Jump & $45^\circ$--$90^\circ$, 7 levels & 100\% & 0.61$^\circ$ / 1.04$^\circ$ & 0.90\% & Apex height 0.57\,cm \\
Front Handstand & $0$ to $-8$\,cm, 9 levels & 100\% & 0.68 / 0.74\,mm & 0.13\% & Base pitch 2.14$^\circ$ \\
Rear Wheelstand & $0$ to $-8$\,cm, 9 levels & 100\% & 0.47 / 0.60\,mm & 0.09\% & Base pitch 1.67$^\circ$ \\
\bottomrule
\end{tabular}
\end{table}

All 8 skills achieve 100\% success across all tested command settings over 8 rollouts per setting, with linear command response.
Mean distance errors on the 4-way translational jumps span 0.69--1.45\,cm, corresponding to 0.96\%--3.68\% relative error, while in-place yaw jumps achieve 0.61$^\circ$--0.75$^\circ$ mean error.
All 9 combinations of the decoupled forward-jump $3\times 3$ grid complete all 8 rollouts per setting without failure, yielding a mean distance error of 0.60\,cm and maximum of 1.51\,cm, alongside a mean apex height error of 0.29\,cm and maximum of 0.70\,cm.
Front handstand and rear wheelstand steady height errors across all 9 levels reach 0.68\,mm and 0.47\,mm, or 0.13\% and 0.09\% relative error, with non-grid interpolated points coinciding closely with offline grid points in Figure~\ref{fig:il_cmd_sweep}(d).
Under full domain randomization across friction $[0.3,1.2]$, center-of-mass shifts, encoder zero offsets, and observation noise, all 8 adjustable skills likewise complete 100\% of rollouts over 8 trials per skill at both 100\% nominal and 75\% scaled commands, with translational jump errors of 1.48--2.56\,cm at 100\% and 0.83--1.12\,cm at 75\%, yaw errors of 1.26$^\circ$--2.26$^\circ$ and 0.70$^\circ$--0.93$^\circ$, and bipedal height errors of 0.71--1.09\,mm and 0.78--0.98\,mm.

Finally, to verify whether adding continuous command modulation degrades imitation fidelity on the nominal reference trajectories, Table~\ref{tab:il_fixed_vs_cmd} compares a fixed-trajectory baseline trained solely on the 8 nominal clips against our command-adjustable policy under the same 8,000-iteration budget.

\begin{table}[htbp]
\centering
\caption{Per-motion tracking comparison before and after adding continuous command modulation across nominal trajectories and off-nominal commands after 8,000 training iterations. Both policies achieve 100\% success on all 8 nominal trajectories. Off-nominal columns report mean primary error across 50\% and 75\% scales for jumps and across all 8 lowered height levels $\Delta h\in[-1,-8]\,\mathrm{cm}$ for bipedal skills.}
\label{tab:il_fixed_vs_cmd}
\setlength{\tabcolsep}{3.6pt}
\begin{tabular}{@{}l cccc cc@{}}
\toprule
\multirow{2}{*}{\textbf{Motion Task}} & \multicolumn{4}{c}{\textbf{Nominal Reference: Before / After}} & \multicolumn{2}{c}{\textbf{Off-Nominal: Before / After}} \\
\cmidrule(lr){2-5} \cmidrule(lr){6-7}
 & Base RMSE (cm) & End Err. (cm) & Joint (rad) & Return & Mean Prim. Err. & Success \\
\midrule
Forward Jump & 2.25 / 1.54 & 2.18 / 1.11 & 0.238 / 0.232 & 0.906 / 0.905 & 36.03 / 1.40\,cm & 100\% / 100\% \\
Backward Jump & 0.92 / 2.76 & 0.06 / 2.89 & 0.248 / 0.223 & 0.909 / 0.900 & 36.25 / 0.91\,cm & 100\% / 100\% \\
Left Jump & 0.87 / 1.93 & 0.49 / 2.07 & 0.222 / 0.254 & 0.934 / 0.928 & 18.11 / 0.58\,cm & 100\% / 100\% \\
Right Jump & 1.05 / 2.04 & 0.68 / 2.50 & 0.231 / 0.272 & 0.933 / 0.927 & 18.00 / 0.52\,cm & 100\% / 100\% \\
Left Yaw Jump & 0.68 / 1.10 & 0.80 / 1.34 & 0.141 / 0.144 & 0.952 / 0.950 & 5.25$^\circ$ / 0.90$^\circ$ & 100\% / 100\% \\
Right Yaw Jump & 0.81 / 0.53 & 1.20 / 0.60 & 0.142 / 0.130 & 0.952 / 0.951 & 5.97$^\circ$ / 0.42$^\circ$ & 100\% / 100\% \\
Front Handstand & 1.05 / 1.13 & 0.44 / 1.03 & 0.157 / 0.180 & 0.973 / 0.971 & 8.43 / 0.55\,mm & 42\% / 100\% \\
Rear Wheelstand & 1.28 / 1.34 & 1.29 / 0.65 & 0.166 / 0.179 & 0.972 / 0.971 & 13.45 / 0.52\,mm & 12\% / 100\% \\
\midrule
8-Motion Mean & 1.11 / 1.55 & 0.89 / 1.52 & 0.193 / 0.202 & 0.941 / 0.938 & --- & --- \\
\bottomrule
\end{tabular}
\end{table}

Table~\ref{tab:il_fixed_vs_cmd} quantifies the trade-off between nominal trajectory precision and off-nominal command generalization.
On the 8 nominal trajectories, both policies achieve 100\% success; adding continuous command modulation lowers mean normalized return by 0.3\% from 0.941 to 0.938 and raises mean joint error by 0.009\,rad from 0.193 to 0.202\,rad, while mean base 3D RMSE increases from 1.11 to 1.55\,cm and mean terminal error increases from 0.89 to 1.52\,cm.
Per-motion nominal differences are mixed: backward, left, and right jumps exhibit higher base RMSE after adding command modulation, whereas forward jump, right yaw jump, and rear wheelstand terminal error improve relative to the fixed-trajectory baseline.
On off-nominal commands, the fixed-trajectory baseline cannot adapt: 50\% and 75\% translational jumps incur 18.00--36.25\,cm landing errors, yaw jumps deviate by 5.25$^\circ$--5.97$^\circ$, and lowered bipedal heights drop to 42\% success at 8.43\,mm error on the front handstand and 12\% success at 13.45\,mm error on the rear wheelstand.
With online motion augmentation enabled, all 8 motions retain 100\% success across tested off-nominal settings, reducing translational jump errors to 0.52--1.40\,cm, yaw errors to 0.42$^\circ$--0.90$^\circ$, and bipedal height errors to 0.52--0.55\,mm.

\section{Conclusion and Future Work}

We presented an offline-to-online pipeline combining $SE(3)$ whole-body trajectory optimization with differentiable world-model imitation learning for agile wheeled-quadruped motions, evaluated in MuJoCo simulation on the ZW1 robot model.
In motion generation, propagating $SE(3)$ Lie-group and tangent-space coordinates through SRBD warm-starting, full-body residual correction, and full-body TO alongside tri-state $\{\mathrm{fixed},\,\mathrm{rolling},\,\mathrm{swing}\}$ contact templates and physical quantity normalization enables all 11 agile motions to meet the feasibility and objective-stability stopping criteria under a single frozen weight set in 24.03\,s and 655 iterations with zero 48\,V derated motor T--N violations.
Removing physical quantity normalization causes all three $\pm 80^\circ$ bipedal tasks to reach the 350-iteration limit without meeting the stopping criteria and increases total solve time by 2.94$\times$, whereas replacing tri-state contact modes with all-rolling constraints increases solve time by 79.1\% and produces unwanted wheel spin with peak angular speeds of 18.63--24.54\,rad/s on in-place jumps.
Relative to omitting the SRBD warm-start, the proposed $SE(3)$ warm-start reduces solve time by 40.8\% for a 1.69$\times$ speedup; residual correction and RNEA torque initialization account for a 16.0\% reduction relative to $SE(3)$ SRBD alone, and the complete $SE(3)$ warm-start pipeline is 11.0\% faster than small-angle Euler SRBD while lowering large-pitch initial residuals.
In motion imitation, the shared online differentiable world-model framework trains two separate 12,000-iteration policies for 8 command-adjustable skills and 3 fixed long-horizon composite skills in 23.3\,min and 22.4\,min, respectively.
Over 8,000 iterations, online motion augmentation yields a 2.56$\times$ end-to-end wall-clock speedup from 41.4\,min to 16.2\,min, cutting total runtime by 60.9\%, and a 2.90$\times$ steady-state throughput increase from 3.25 to 9.42\,it/s over real-time GPU online iterative IK, matching jump and bipedal height tracking errors while incurring moderately larger bipedal pitch error.
Across all tested command settings over 8 rollouts per setting, the 12,000-iteration policies complete 100\% of rollouts without failure termination; relative to a fixed-trajectory baseline, continuous command modulation reduces nominal return by 0.3\% and increases mean nominal base RMSE from 1.11 to 1.55\,cm while cutting off-nominal jump errors from 18.00--36.25\,cm to 0.52--1.40\,cm and raising off-nominal bipedal success from 12\%--42\% to 100\%.

All evaluations in this study were carried out in MuJoCo simulation on flat terrain.
Future work will focus on two directions.
First, we will deploy omnidirectional jumping, continuous bipedal height control, and long-horizon composite motions on the physical ZW1 prototype, incorporating online dynamics alignment to compensate for sim-to-real actuator mismatch.
Second, we will integrate onboard vision and LiDAR perception to extend continuous command-adjustable skills to autonomous obstacle crossing and foothold selection on unstructured terrain.

\section*{Acknowledgments}

The authors acknowledge Google Gemini for assistance with English language polishing of this manuscript.
All technical formulations, experimental data, analyses, and conclusions are the sole work and responsibility of the authors.

\bibliographystyle{unsrtnat}
\bibliography{references}

\end{document}